\documentclass[10pt,twocolumn,letterpaper]{article}
\usepackage[T1]{fontenc}
\usepackage[pagenumbers]{cvpr}
\usepackage{graphicx,booktabs,multirow,amsmath,amssymb,amsthm,xcolor,url,algorithm,hyperref,microtype}
\usepackage[noend]{algpseudocode}%
\usepackage[capitalize]{cleveref}

\crefname{assumption}{Assumption}{Assumptions}
\crefname{algorithm}{Algorithm}{Algorithms}
\graphicspath{{figures/}}
\renewcommand{\textfraction}{0.05}\renewcommand{\dbltopfraction}{0.85}\renewcommand{\dblfloatpagefraction}{0.85}
\newcommand{\method}{RayMem}

\title{RayMem: Ray-Indexed Memory\\for Consistent Video World Models}
\author{%
Leyan Chen$^{1,2,*}$\qquad Li Ding$^{1,2,*}$\qquad Yang Hu$^{4,2}$\\[3pt]
Xuanming Shang$^{1,2}$\qquad Yuhang Han$^{3,1,2}$\qquad Zequn Yang$^{1,2,\dagger}$\\[5pt]
$^{1}$\,Shanghai Jiao Tong University\\
$^{2}$\,Shadoweave\\
$^{3}$\,The Hong Kong University of Science and Technology (Guangzhou)\\
$^{4}$\,Shanghai University of Finance and Economics\\[5pt]
{\small $^{*}$\,Equal contribution.\quad $^{\dagger}$\,Corresponding author.}
}

\hypersetup{
  hidelinks,
  pdftitle={RayMem: Ray-Indexed Memory for Consistent Video World Models},
  pdfauthor={Leyan Chen, Li Ding, Yang Hu, Xuanming Shang, Yuhang Han, Zequn Yang}
}
\newcommand{\mainsec}[1]{Sec.~#1 of the main paper}
\newcommand{\maintab}[1]{Tab.~#1 of the main paper}
\newcommand{\mainfig}[1]{Fig.~#1 of the main paper}
\newcommand{\mainalg}[1]{Alg.~1 of the main paper}
\begin{document}
\twocolumn[{%
\renewcommand\twocolumn[1][]{#1}%
\maketitle
\begin{center}
\captionsetup{type=figure}
\includegraphics[width=\textwidth]{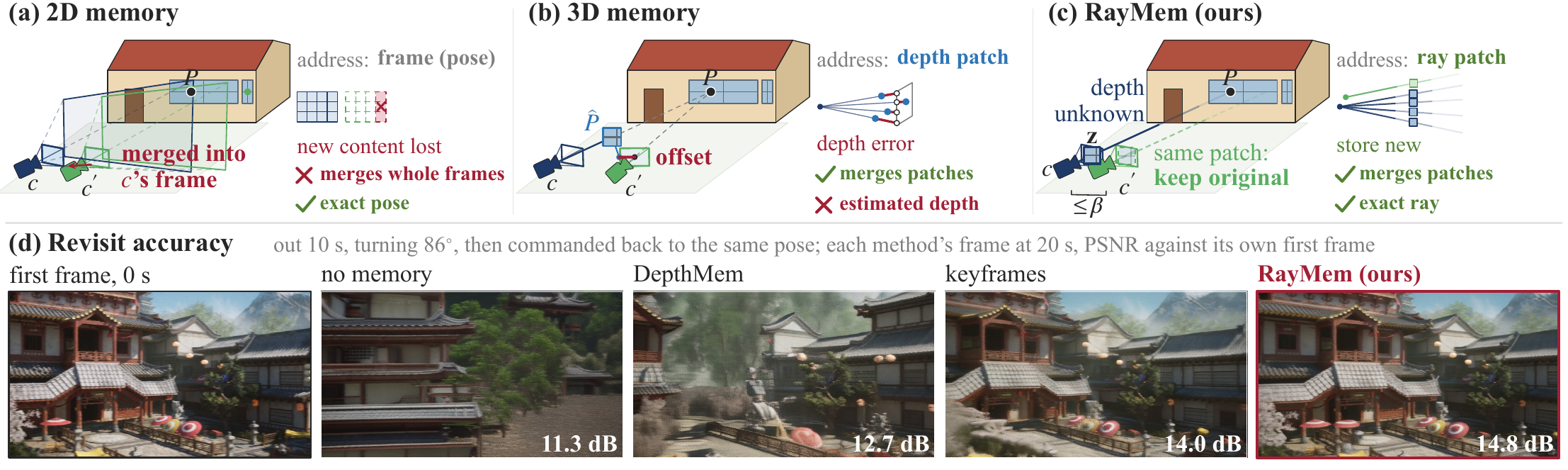}
\vspace{-4.5mm}
\caption{\textbf{The address decides what merging costs.} (a)~2D memory: whole frames at exact poses; a merge discards what only $c'$ sees. (b)~3D memory: patches at estimated depth; stored content lands at the wrong pixel. (c)~\method: patches on exact rays; repeats dropped, new content kept. (d)~Commanded back to the start pose after 20\,s: each method's frame, with PSNR against its own first frame.}
\label{fig:teaser}
\label{fig:motivation}
\vspace{.5mm}
\end{center}
}]
\begin{abstract}
Video world models rely on memory to keep the scenes they generate consistent. Addressable memories, which store past content under an address, are particularly effective for this purpose, but what they store grows with the length of the video. Controlling this growth requires merging the addresses that hold the same content. 2D memories take the camera pose of a whole frame as the address and merge at frame granularity; views from different poses differ in content, so a merge introduces error. 3D memories address each patch by a 3D point and merge at patch granularity, but the point is derived from depth estimated on generated frames, and the estimation error is written into the memory. In this work, we present \method, a depth-free memory whose unit is the ray--patch record: a latent patch addressed by the ray along which it was observed. The ray addresses each patch individually, yet follows exactly from the commanded camera pose, so neither writing nor reading estimates depth. At write time, a new observation merges into a stored record when their rays nearly coincide and their latents agree, so repeated content adds no storage. At read time, \method\ retrieves the records whose rays enter the view of the target camera. We compare \method\ with representative 2D and 3D memories on Wan2.1-1.3B. On revisit trajectories of equal generation length, \method\ achieves the highest revisit consistency, improving revisit PSNR by 1.1\,dB over 2D memories and by 2.6\,dB over 3D memories.
\end{abstract}

\section{Introduction}
\label{sec:intro}

Video world models simulate how an environment responds to actions by generating the frames an agent would observe, and are promising as game engines and simulators for embodied agents~\cite{genie,oasis,Matrix_Game_3_5,WorldPlay}. To generate unbounded videos, most denoise one short block at a time, conditioned on the commanded camera and a window of recent context~\cite{Diffusion_Forcing,dfot,Self_Forcing}. This window, however, bounds what the model remembers: a place revisited after it has left the window is regenerated rather than recalled~\cite{Memory_Survey,MIND,Orbia}. A persistent world therefore requires a memory of content beyond the window.

Recurrent memories~\cite{Long_Context_SSM,RAD,World_T3} compress the history into a learned state of fixed size, so older observations fade as generation proceeds~\cite{Region_Slot_Memory}. \emph{Addressable} memories instead store past content under an address and return the content itself when a target camera needs it~\cite{WorldMem,Context_as_Memory,GEN3C}. What they store, however, grows with the length of the video, and most of it is repetition: consecutive frames overlap, a turning camera sweeps back over known directions, and a return repeats entire views. On our test trajectories, 57\% of the patches offered to memory are merged by our write rule (\cref{sec:vwm}). Controlling this growth requires merging the addresses that hold the same content, while keeping observations that conflict with it.

Whether a merge is safe depends on the address (\cref{fig:teaser}a--c). 2D memories~\cite{WorldMem,Context_as_Memory,Coverage_Retrieval} take the camera pose of a whole frame as the address. The pose is exact, but views from different poses share only part of their content, so a 2D memory either keeps both frames and grows with time, or merges or prunes whole frames~\cite{L2M,FramePack,RELIC} and loses the content in which they differ. 3D memories~\cite{GEN3C,VMem_Surfel,Honeycomb} address each patch by a 3D point and merge at patch granularity, but the point comes from depth estimated on generated frames. When the depth is wrong, the stored content appears at the wrong place in later views, and repeated observations of one surface fail to merge. Generated frames have no ground-truth depth, so these errors go undetected. A memory that merges safely therefore needs an address that is both patch-granular and exact.

We observe that the observation ray of a patch is such an address: given the commanded camera and its intrinsics, every latent patch lies on an exact ray, and only its depth is unknown. Building on this, we present \method, a depth-free memory whose unit is the \emph{ray--patch record}, a native latent patch addressed by the ray along which it was observed (\cref{fig:method}). At write time, a new observation merges into a stored record along the same direction when the camera centres nearly coincide, or when they lie within a short baseline and the latents agree. Latent agreement tests identity without depth, because two such observations show the same content exactly when no parallax separates them, and parallax shows in the latents. An observation that fails the test becomes a new record, so conflicting contents along one direction coexist as layers, and repeated content adds no storage. At read time, \method\ retrieves the records whose rays enter the target frustum, a test that is exact without depth, and places them by direction into a few past cameras facing the target. Each token keeps its source camera, so the generator resolves depth through its own camera-aware attention~\cite{prope}. Every merge error is thus bounded by thresholds that the memory checks (\cref{sec:rays}), and \method\ adds no learnable parameters and no auxiliary model.

We compare \method\ with a representative 2D memory~\cite{Context_as_Memory} and two 3D memories~\cite{GEN3C,Latent_Spatial_Memory}, all re-implemented on Wan2.1-1.3B~\cite{wan21} and evaluated on 104 held-out revisit trajectories of equal generation length. \method\ achieves the highest revisit consistency on every metric (\cref{fig:teaser}d), raising revisit PSNR from 13.38 to 14.44\,dB over the 2D memory ($+1.06$\,dB) and from 11.80\,dB over the stronger 3D memory ($+2.64$\,dB).

Our contributions are as follows:
\begin{itemize}
\item We discuss how the address of an addressable memory decides whether repeated content can be merged safely, and show that the observation ray, unlike a frame pose or an estimated 3D point, is an address that is both patch-granular and exact (\cref{sec:motivation}).
\item We present \method, which stores generated latent patches as ray--patch records, merges repeats by ray and latent agreement while keeping conflicts as layers, and retrieves by exact frustum visibility, without estimating depth or adding parameters (\cref{sec:method}).
\item We show on Wan2.1-1.3B that \method\ gives the most consistent revisits among re-implemented 2D and 3D memories, and trace the gain to its address with a matched address ablation and an analysis of retrieval coverage and storage growth (\cref{sec:experiments}).
\end{itemize}

\section{Background and Analysis}
\label{sec:motivation}

\subsection{Video world model memory}
\label{sec:vwm}

A video world model $G$ generates a video one block at a time from the commanded cameras $\pi_t$ and a key--value cache of the most recent $w$ blocks~\cite{genie,oasis,Matrix_Game_3_5,wan21,Diffusion_Forcing,dfot,Self_Forcing}; the cameras enter through camera-aware encodings such as PRoPE~\cite{prope}. Content older than $w$ blocks no longer conditions the next block (\cref{fig:teaser}), so an addressable memory stores it under an address and returns it when a target camera needs it. We describe what it stores at the resolution of the generator's latent patches. Each patch is an observation $o_i=(\mathbf z_i,\mathbf c_i,\mathbf v_i)$: its latent $\mathbf z_i$, and the centre $\mathbf c_i$ and direction $\mathbf v_i$ of its ray, both given by the commanded camera and its intrinsics. Only its depth $d_i$, and hence its location $\mathbf p_i=\mathbf c_i+d_i\mathbf v_i$, is unknown. The memory represents each observation of the generated history $\mathcal H_t=\{o_i\}$ by a record with latent $\tilde{\mathbf z}_i$ and address $\tilde{\mathcal A}_i$, and departs from the history by
\begin{equation}
\mathcal E=\frac{1}{|\mathcal H_t|}\sum_{o_i\in\mathcal H_t}\Big(\|\mathbf z_i-\tilde{\mathbf z}_i\|^2+\frac{\operatorname{dist}(\mathbf p_i,\tilde{\mathcal A}_i)}{d_i}\Big),
\label{eq:error}
\end{equation}
where $\operatorname{dist}$ is the Euclidean distance from $\mathbf p_i$ to the locations that the address admits: the point itself for a 3D point, and the ray for a ray or for a pixel of a frame pose. The error asks whether each content survived and whether it is still where it was seen. Storing every observation gives $\mathcal E=0$ but grows with the length of the video. Much of this growth repeats stored content: on our 104 test trajectories, \method\ offers 70,400 patches per trajectory to memory, and 57\% of them are merged by its write rule (\cref{sec:write}).
Controlling this growth requires merging, so that a repeated observation is represented by an existing record instead of a new one. Whether a merge is safe, that is, whether it leaves $\mathcal E$ unchanged, depends on the address. \Cref{fig:motivation}a--c follows one case: camera $c$ sees the spot $P$, a nearby camera $c'$ sees it again, and the memory merges what $c'$ repeats.

\subsection{2D memories: frames as addresses}
\label{sec:frame_lib}

2D memories~\cite{WorldMem,Context_as_Memory,Coverage_Retrieval} take the camera pose of a whole frame as the address, and merge or prune whole frames~\cite{L2M,FramePack,RELIC}. The pose is exact, so a frame that is kept carries no address error. The merge, however, acts at frame granularity (\cref{fig:motivation}a). When the frame of $c'$ is merged into that of $c$, the patches of $c'$ that $c$ also sees remain represented, but those that only $c'$ sees, such as the right window, lose their content, each with a content error of at least $\kappa$, the smallest squared latent distance between unrelated content. If a fraction $m$ of the frames is merged, and a fraction $\rho$ of the patches of a merged frame are seen only by it,
\begin{equation}
\mathcal E_{\mathrm{2D}}\;\ge\;m\,\rho\,\kappa .
\label{eq:floor_2d}
\end{equation}
Views from different poses differ in content, so $\rho>0$: every merge that saves storage introduces error, and a 2D memory is exact only while it does not merge.

\subsection{3D memories: estimated points as addresses}
\label{sec:3d_mem}

3D memories~\cite{GEN3C,VMem_Surfel,Honeycomb,Latent_Spatial_Memory} address each patch by a 3D point $\hat{\mathbf p}_i=\mathbf c_i+\hat d_i\mathbf v_i$ and merge observations whose points coincide. The merge acts at patch granularity, so new content is kept, but the address is derived from depth estimated on generated frames (\cref{fig:motivation}b). Because $\hat{\mathbf p}_i$ lies on the ray of $o_i$, its address error is the relative depth error $|\hat d_i-d_i|/d_i$, whose mean is the AbsRel of the estimator. The error corrupts the merge: views of one surface whose estimates disagree are stored twice, and different contents whose estimates coincide are merged. If the stored points keep a mean relative error of at least $\varepsilon_0>0$, then, since the content term is non-negative,
\begin{equation}
\mathcal E_{\mathrm{3D}}\;\ge\;\varepsilon_0
\label{eq:floor_3d}
\end{equation}
for any capacity and any amount of merging. The floor is written into the memory with the content, and generated frames have no ground-truth depth, so the memory cannot detect it. It is substantial even on real images, where Depth Anything~V2 reports zero-shot AbsRel from 0.045 on NYUv2 to 0.487 on Sintel~\cite{DepthAnythingV2}.

\subsection{Rays as addresses}
\label{sec:rays}

A safe merge therefore needs an address that is both patch-granular and exact. The observation ray $(\mathbf c_i,\mathbf v_i)$ is such an address: it is as fine as a 3D point and as exact as a camera pose, and only the depth along it is unknown (\cref{fig:motivation}c). \method\ merges a new observation into a stored record along the same direction when their centres nearly coincide, or when they lie within $\beta$ and their latents agree within $\delta$ (\cref{sec:write}). An observation that is stored contributes no error, because its ray contains its true location. A merged one is represented by a record whose latent differs by at most $\delta$ and whose ray starts within $\beta$, so it contributes at most $\delta+\beta/d_i$. For merges made by latent agreement,
\begin{equation}
\mathcal E_{\mathrm{Ray}}\;\le\;\delta+\beta\,\mathbb E_i\big[d_i^{-1}\big]\;\xrightarrow[\;\beta,\delta\to0\;]{}\;0 .
\label{eq:limit_ray}
\end{equation}
Merges between nearly coinciding centres skip the latent test and are bounded in \cref{sec:write}. Unlike \cref{eq:floor_2d}, the bound does not grow with the amount of merging, because only repeated content is merged and new content is always stored. Unlike \cref{eq:floor_3d}, it has no floor, because no depth is estimated, and it is set by thresholds that the memory checks at every merge. \Cref{sec:method} builds \method\ on this address.

\section{\method}
\label{sec:method}

\begin{figure*}[t]
\centering
\includegraphics[width=.96\textwidth]{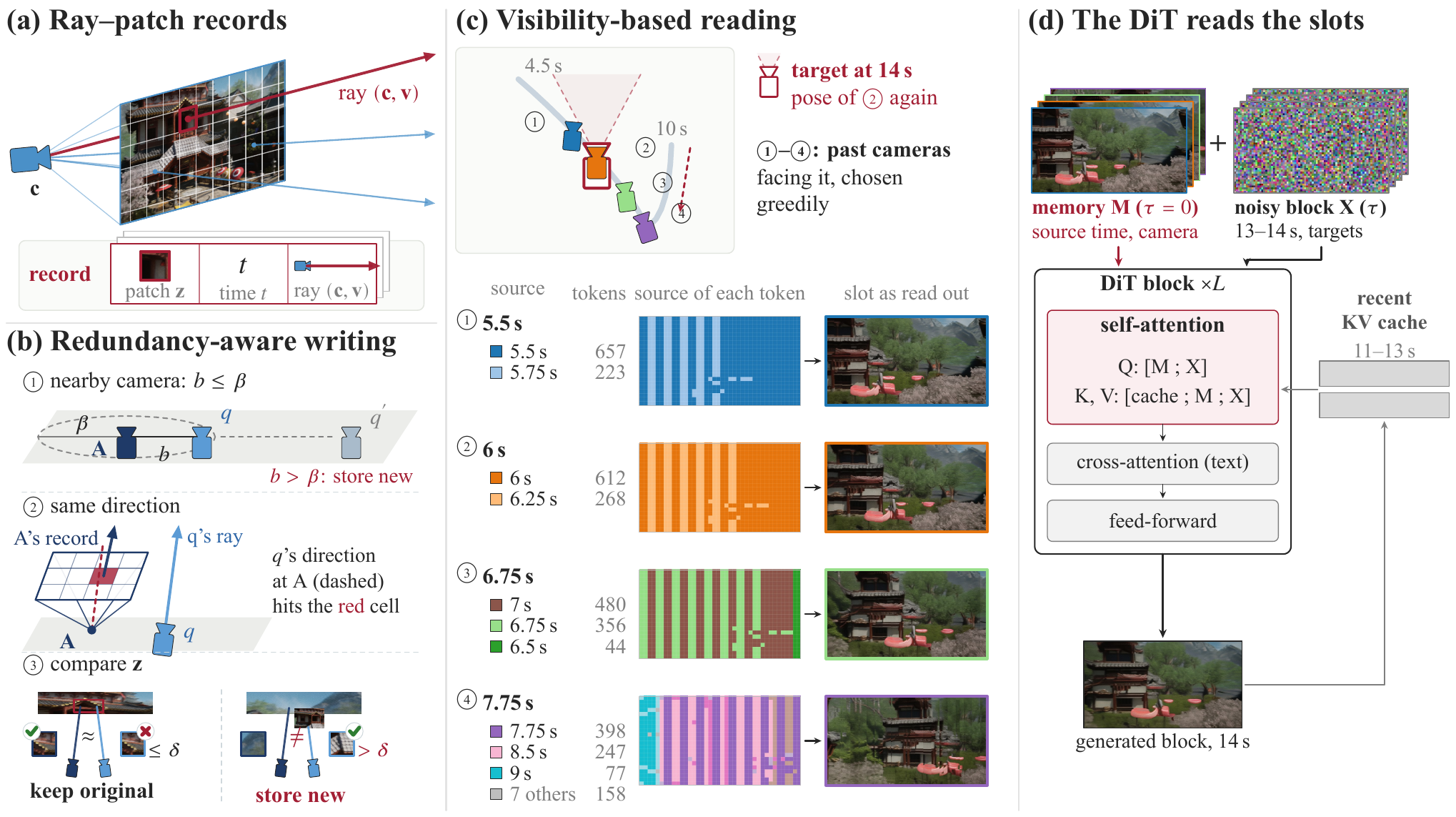}
\caption{\textbf{Overview of \method.} (a) Each patch is stored with its source time on the ray from its camera, without depth. (b) A new patch is discarded if a record from a camera within $\beta$ looks the same way and its latent agrees within $\delta$. (c) A real read at 14\,s: records whose rays enter the target view are placed by direction into four past cameras. (d) The DiT attends from $[M;X]$ to $[\text{cache};M;X]$.}
\label{fig:method}
\end{figure*}

\method\ is a memory that operates beside the block-wise generator of \cref{sec:vwm}, a causal video diffusion model conditioned on text, on the commanded cameras through projective positional encoding (PRoPE)~\cite{prope}, and on the key--value cache of the most recent blocks. After each block, the patches of its frames are written into a pool of ray--patch records; before the next block, the records its cameras could see are read back as additional context. Each memory token keeps its own source time, image position and camera, to which rotary encoding and PRoPE are applied exactly as for context tokens, so the generator relates it to the target view through the geometric encoding it already uses and needs no other change. \Cref{fig:method} illustrates the record, writing and reading, and \cref{alg:raymem} gives the complete loop; \cref{sec:integration} covers training and inference.

\subsection{Ray--patch records}
\label{sec:record}

A patch of a generated frame shows whatever lies along one ray, from the camera centre through that patch. The camera is commanded, so the ray is known exactly; only the depth along it is unknown. \method\ therefore addresses each patch by its ray rather than by a point in 3D (\cref{fig:method}(a)). Patches are taken from one frame per latent frame, decoded and re-encoded as a single image with the generator's VAE. A record keeps only the latent patch, its source time and its pixel. The ray is recomputed from the camera history whenever it is needed, so a record costs one latent patch and a few bytes of metadata, and no depth is ever estimated or stored.

\subsection{Redundancy-aware writing}
\label{sec:write}

Writing must decide whether a new patch shows content that is already stored. Without depth this cannot be decided by position, so \method\ decides it along rays (\cref{fig:method}(b) and \textsc{Write} in \cref{alg:raymem}). A patch is compared only with records that look in the same direction from a nearby camera. If the two camera centres nearly coincide, the rays are the same and observe the same content at any depth. If the camera has moved a little, the content along the direction may be a distant surface whose parallax stays below one patch, or a near object that now occludes the direction. The latents agree in the first case and differ in the second, which the latent test separates. The latents are normalised per channel, and $\delta$ is calibrated once so that unrelated patch pairs rarely pass. Observations whose centres are more than $\beta$ apart are not compared.

A matched patch is discarded, and the stored latent is never updated. Keeping the earliest observation anchors the content that the model generated first, while the recent cache already supplies the newest appearance. A drifted return therefore cannot overwrite the evidence that could correct it. The same reasoning explains why the coincidence test skips the latent comparison: at the same camera position, a disagreement reflects generation drift rather than a different scene. This test is the only merge not covered by the bound in \cref{eq:limit_ray}, and its address error is at most $\beta_0/d_i$. An unmatched patch becomes a new record, so observations along one direction whose latents disagree, such as a near occluder and the surface behind it, coexist as layers without the memory deciding which is nearer. Because only distinct content is added, the pool grows with the explored scene rather than with the length of the trajectory, as a 3D memory does.

\subsection{Visibility-based reading}
\label{sec:read}

\begin{algorithm}[t]
\caption{Generation with \method. A record $j$ stores a latent patch $\mathbf z_j$, its source time $t_j$ and its pixel $\mathbf u_j$. Its ray, with centre $\mathbf c_j$ and direction $\mathbf v_j$, is recomputed from the camera $\pi_{t_j}$; no depth is stored. Parameters: radii $\beta_0<\beta$, latent threshold $\delta$, angle $\theta_{\max}$, slot count $m$.}
\label{alg:raymem}
\footnotesize
\begin{algorithmic}[1]
\Require target cameras $\Pi_b$ of each block $b=1,\dots,B$
\State $\mathcal S\gets\emptyset$;\ \ $\mathcal C\gets\emptyset$ \Comment{record pool; KV cache}
\For{$b=1,\dots,B$}
  \State $M\gets\textsc{Read}(\mathcal S,\Pi_b)$ \Comment{empty for $b=1$}
  \State $X\gets$ Gaussian noise
  \For{each sampling step} \Comment{$M$ stays clean}
    \State denoise $X$ with $G$: queries $[M;X]$, keys $[\mathcal C;M;X]$
  \EndFor
  \State add $X$, encoded without $M$, to $\mathcal C$; drop oldest block
  \State $\textsc{Write}(\mathcal S,X)$
\EndFor
\Procedure{Write}{$\mathcal S,X$}
  \ForAll{frames of $X$, at time $t$ with camera $\pi_t$}
    \State decode the frame, re-encode it as a single image
    \State $\mathcal S_0\gets\mathcal S$ \Comment{compare with earlier frames}
    \ForAll{patches $\mathbf z_i$ at pixel $\mathbf u_i$}
      \State $\mathbf c_i\gets$ centre of $\pi_t$;\ \ $\mathbf v_i\gets$ ray through $\mathbf u_i$
      \State $A\gets\{j\in\mathcal S_0:\ \|\mathbf c_i-\mathbf c_j\|\le\beta$, and $\mathbf v_i$
      \Statex \hspace{6.4em}falls in pixel $\mathbf u_j$ of $\pi_{t_j}\}$ \Comment{same direction}
      \If{$\exists j\in A:\ \|\mathbf c_i-\mathbf c_j\|\le\beta_0$}
        \State discard $i$ \Comment{same ray}
      \ElsIf{$\exists j\in A:\ \|\mathbf z_i-\mathbf z_j\|^2\le\delta$}
        \State discard $i$ \Comment{same content, keep $\mathbf z_j$}
      \Else
        \State add $(\mathbf z_i,t,\mathbf u_i)$ to $\mathcal S$ \Comment{new, or a layer}
      \EndIf
    \EndFor
  \EndFor
\EndProcedure
\Function{Read}{$\mathcal S,\Pi_b$}
  \State $\mathcal V\gets\{j\in\mathcal S:\ t_j$ before the blocks in $\mathcal C\}$
  \State $\mathcal V\gets\{j\in\mathcal V:$ ray $\mathbf c_j{+}\lambda\mathbf v_j$ ($\lambda\ge0$) enters a view $\pi\in\Pi_b$,
  \Statex \hspace{5.2em}at most $\theta_{\max}$ from the axis of $\pi\}$ \Comment{any depth}
  \State $\mathcal Q\gets$ past write cameras near $\Pi_b$ and facing it
  \ForAll{$\pi\in\mathcal Q$} \Comment{draw $\mathcal V$ as seen from $\pi$}
    \ForAll{$j\in\mathcal V$} \Comment{$I_\pi$: grid of patch cells}
      \State $I_\pi[\text{cell hit by }\mathbf v_j]\gets j$, unless it holds a $j'$ with
      \Statex \hspace{4.8em}$\mathbf c_{j'}$ nearer to $\pi$ \Comment{no depth}
    \EndFor
  \EndFor
  \State $M\gets[\,]$;\ \ $U\gets\mathcal V$ \Comment{$U$: records not yet in $M$}
  \For{$k=1,\dots,m$} \Comment{greedy coverage}
    \State $\pi^\ast\gets\arg\max_{\pi\in\mathcal Q}|I_\pi\cap U|$
    \State $M\gets[M;\,I_{\pi^\ast}]$;\ \ $U\gets U\setminus I_{\pi^\ast}$;\ \ $\mathcal Q\gets\mathcal Q\setminus\{\pi^\ast\}$
  \EndFor
  \State \Return $M$ \Comment{token $j$ keeps $t_j$, $\mathbf u_j$, $\pi_{t_j}$}
\EndFunction
\end{algorithmic}
\end{algorithm}

Writing leaves depth unresolved, and reading delegates it to the generator. The location of a record is unknown, but whether its content can appear in a target view is decidable exactly: its ray, from the camera centre outward, either passes through the frustum of a target camera at some depth or does not (\textsc{Read} in \cref{alg:raymem}). Each face of the frustum bounds the depth along the ray linearly, so the test is exact and inexpensive. Rays that meet the view at a grazing angle, more than $\theta_{\max}$ from its axis, are rejected. The resulting set is conservative: it admits every record whose content could lie in the target view, and the generator determines which content lies in front. Records from blocks that are still in the key--value cache are left out, since the cache already holds their content, unless fewer than one frame of older records remains.

The generator reads context as whole views, so the candidates are returned as views rather than as a set of patches. A candidate is placed into a past write camera at the pixel its direction falls on, which requires no depth. Where several land on one pixel, the record whose camera is nearest is kept, because its parallax from that viewpoint is smallest. Each resulting slot is a virtual keyframe, the content of the memory as seen from one past position (\cref{fig:method}(c)). The $m$ cameras are chosen greedily by how many candidates not yet shown each adds, so that the slots cover the candidates with little repetition. A slot serves only as a container: each token keeps its own encodings (\cref{sec:method}), and nothing is warped to the target view, because a warp without depth would reintroduce the estimate that writing avoided.

\subsection{Training and inference}
\label{sec:integration}

At inference, the generator and the memory alternate as in \cref{alg:raymem}; \cref{fig:method}(c)--(d) traces one read on a real revisit and how the generator consumes it. The memory sees only generated frames; the first read returns nothing, so memory first conditions the second block. When several stored records match, the observation is merged into the nearest one. \method\ has no learnable parameters and uses no model other than the generator's VAE.

Memory tokens enter the generator as context tokens, but their distribution is new: a slot mixes patches from several source frames, selected by visibility rather than recency. We therefore fine-tune the generator with teacher forcing, running \cref{alg:raymem} on ground-truth videos. For block $b$, the cache $\mathcal C_b$ holds the clean ground-truth latents of the preceding blocks, and $M_b=\textsc{Read}(\mathcal S,\Pi_b)$ is read from a pool written with the ground-truth frames before $b$. The block is noised to $X_b^\tau=(1-\tau)X_b+\tau\boldsymbol\epsilon$, and the generator is trained with its original flow-matching objective,
\begin{equation}
\mathcal L=\mathbb E_{b,\tau,\boldsymbol\epsilon}\Big\|G\big(X_b^\tau,\tau;\,\mathcal C_b,M_b,\Pi_b\big)-(\boldsymbol\epsilon-X_b)\Big\|^2 .
\label{eq:loss}
\end{equation}
The only change from training without memory is the condition $M_b$. Since the pool is written from ground truth, training requires no rollout. For a fraction of the clips we set $M_b=\varnothing$, so that the generator remains usable without memory. At inference, however, the pool is written from generated frames, which drift from the scene. Keeping the earliest observation limits this gap, since a record is never replaced by a later, more drifted one, and in the 60\,s stage we noise a random subset of the written frames by the forward process to imitate drift.

\section{Experiments}
\label{sec:experiments}

\begin{table*}[t]
\centering
\caption{\textbf{Memory performance on the test trajectories.} Storage after 20\,s; time per video on one H100.}
\label{tab:main}
\small
\setlength{\tabcolsep}{3pt}
\begin{tabular}{@{}llcccccccccc@{}}
\toprule
& & \multicolumn{5}{c}{Self-consistency} & \multicolumn{2}{c}{Ground-truth consistency} & \multicolumn{3}{c}{Cost} \\
\cmidrule(lr){3-7}\cmidrule(lr){8-9}\cmidrule(l){10-12}
Method & Memory & \shortstack{PSNR$\uparrow$\\(dB)} & SSIM$\uparrow$ & LPIPS$\downarrow$ & DINO$\uparrow$ & \shortstack{Dream-\\Sim$\downarrow$} & \shortstack{PSNR$\uparrow$\\(dB)} & LPIPS$\downarrow$ & \shortstack{Storage\\(MB)} & \shortstack{VRAM\\(GiB)} & \shortstack{Time\\(s)} \\
\midrule
No memory & -- & 12.05 & 0.351 & 0.596 & 0.577 & 0.395 & 11.37 & 0.636 & -- & 12.05 & 170 \\
Full-KV & KV history & 11.61 & 0.335 & 0.572 & 0.572 & 0.310 & 11.29 & 0.603 & -- & 54.73 & 292 \\
Context-as-Memory~\cite{Context_as_Memory} & 2D frames & 13.38 & 0.400 & 0.466 & 0.760 & 0.201 & 13.21 & 0.467 & 9.0 & 12.05 & 275 \\
GEN3C~\cite{GEN3C} & 3D points & 11.77 & 0.327 & 0.609 & 0.546 & 0.391 & 11.14 & 0.646 & 45.7 & 18.31 & 312 \\
LSM-World~\cite{Latent_Spatial_Memory} & 3D latents & 11.80 & 0.344 & 0.591 & 0.553 & 0.384 & 11.12 & 0.639 & 20.9 & 17.50 & 450 \\
\midrule
\method & ray patches & \textbf{14.44} & \textbf{0.447} & \textbf{0.401} & \textbf{0.831} & \textbf{0.129} & \textbf{13.90} & \textbf{0.412} & 4.1 & 12.05 & 301 \\
\bottomrule
\end{tabular}
\end{table*}

\begin{figure*}[t]
\centering
\includegraphics[width=.94\textwidth]{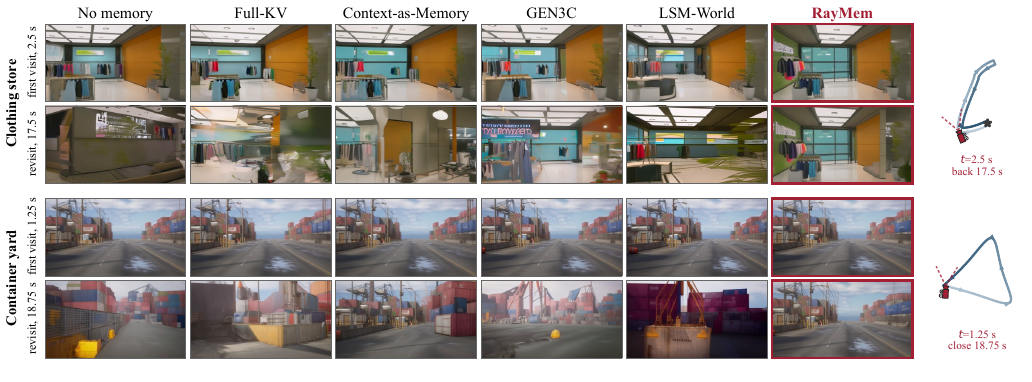}
\caption{\textbf{Performance of \method\ and the baselines on two test trajectories}, an out-and-back path (top) and a loop (bottom). Each method shows its first visit and its revisit at the same commanded pose; insets: the camera paths from above.}
\label{fig:qual}
\end{figure*}

\subsection{Experimental Setup}
\label{sec:setup}

\paragraph{Datasets.}
We use the Unreal Engine recordings of Context-as-Memory~\cite{Context_as_Memory} in eight environments. Training uses 2,400 clips of 20 seconds from 63 recordings: 1,200 walking clips and 1,200 return clips that retrace their path after 10 seconds. The test set contains 104 trajectories of 20 seconds from eight recordings unseen in training. Of these, 56 are return trajectories, retracing the outbound path, and 48 are loop trajectories, coming back to a place from a different heading. A trajectory is the commanded camera path; in every one, the revisited content leaves the view before the camera returns, at least six seconds after the first visit.

\paragraph{Implementation details.}
All methods fine-tune the same 1.3B block-wise generator derived from Wan2.1~\cite{wan21} from the same checkpoint for 600 steps on the same data (AdamW, learning rate $10^{-6}$, batch 8, eight H100 GPUs); one sixth of the clips are trained without memory. \method\ uses $\beta_0=0.1$ and $\beta=0.25$ in scene units (about 0.25\,s of camera motion), a calibrated $\delta$, $\theta_{\max}=60^\circ$ and $m=4$. All rollouts use 20 sampling steps and guidance 3.

\paragraph{Baselines.}
\emph{No memory} is the plain generator of \cref{sec:vwm}: each block sees only the recent key--value window, so revisited content must be generated anew. \emph{Full-KV} keeps the key--value states of the whole history in that window. \emph{Context-as-Memory}~\cite{Context_as_Memory} is a 2D memory: it stores every generated frame with its camera and feeds the frames whose views overlap the target as context. \emph{GEN3C}~\cite{GEN3C} (3D) lifts generated frames into a point cloud with estimated depth and renders it into the target view; \emph{LSM-World}~\cite{Latent_Spatial_Memory} (3D, latents) stores latent features at points from estimated depth and projects them into the target view. All baselines are re-implemented on our generator.

\begin{table*}[t]
\centering
\caption{\textbf{Results on the Orbia benchmark}~\cite{Orbia} (720 cases, official evaluator). Overall $=0.25\,$(camera control $+$ visual quality) $+\,0.2\,$temporal stability $+\,0.1\,$(input preservation $+$ content persistence $+$ 3D self-consistency).}
\label{tab:orbia}
\footnotesize
\setlength{\tabcolsep}{2.2pt}
\begin{tabular}{@{}lcllllccccccc@{}}
\toprule
Model & Params & Memory & Stored unit & Address & Grows with & \shortstack{Camera\\control} & \shortstack{Visual\\quality} & \shortstack{Input\\preserv.} & \shortstack{Content\\persist.} & \shortstack{3D self-\\consist.} & \shortstack{Temporal\\stability} & Overall \\
\midrule
WorldCrafter-Fast~\cite{WorldCrafter} & 14B & implicit & 3D-aware tokens & camera pose & time & 85.79 & 73.26 & 78.21 & 84.77 & 70.72 & 86.85 & 80.50 \\
Lyra 2.0~\cite{Lyra_2} & 14B & 3D & frames + geometry & est.\ depth & time & 81.64 & 71.37 & 68.79 & 70.25 & 61.51 & 82.31 & 74.77 \\
GEN3C~\cite{GEN3C} & 7B & 3D & RGB points & est.\ depth & time & 75.51 & 67.55 & 75.23 & 68.58 & 60.16 & 78.96 & 71.95 \\
Matrix-Game 3.5~\cite{Matrix_Game_3_5} & 5B & 3D & latent patches & est.\ depth & time & 64.18 & 74.03 & 66.93 & 60.82 & 54.61 & 76.41 & 68.07 \\
HY-WorldPlay~\cite{WorldPlay} & 8B & 2D & frames & camera pose & time & 45.26 & 72.06 & 66.84 & 69.84 & 70.34 & 77.32 & 65.50 \\
SANA-WM~\cite{SANA_WM} & 2.6B & implicit & recurrent state & -- & fixed & 59.39 & 73.22 & 63.19 & 51.95 & 54.10 & 75.03 & 65.08 \\
Voyager~\cite{Voyager} & 13B & 3D & RGB-D points & gen.\ depth & scene & 60.92 & 68.05 & 58.65 & 43.72 & 46.32 & 78.04 & 62.72 \\
Astra~\cite{Astra} & 1.3B & 2D & recent frames & recency & fixed & 28.45 & 61.30 & 59.38 & 44.74 & 59.91 & 67.31 & 52.30 \\
\midrule[1pt]
\method & 1.3B & ray & latent patches & ray & scene & 67.54 & 66.34 & 66.51 & 69.47 & 68.17 & 78.19 & 69.52 \\
\bottomrule
\end{tabular}
\end{table*}

\begin{figure*}[t]
\centering
\includegraphics[width=.97\textwidth]{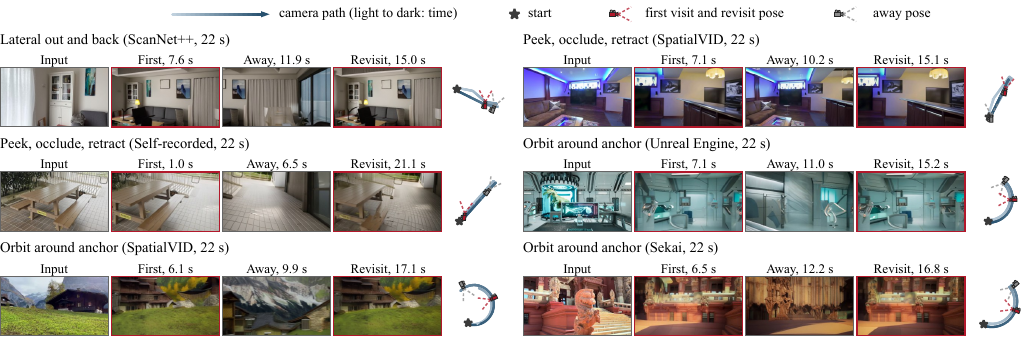}
\caption{\textbf{\method\ on Orbia.} Per case: input image, first visit, a frame looking away, and the revisit at the same pose; right: camera path.}
\label{fig:orbia_qual}
\end{figure*}

\paragraph{Metrics.}
We measure image consistency with PSNR, SSIM, LPIPS~\cite{lpips}, DINOv2 similarity~\cite{dinov2} and DreamSim~\cite{dreamsim}, averaged over trajectories. For revisits we compute them in two ways. \emph{Self-consistency} compares a revisit frame with the frame the same rollout generated at the same pose, and so tests whether the model reproduces its own earlier content. On a return trajectory, frame $t$ is paired with frame $320-t$, which has the same commanded pose, for $t=4,8,\dots,80$ (the first 5\,s against the last 5\,s, 20 pairs). On a loop trajectory, every pair of latent frames whose commanded cameras lie within 0.3 scene units and $15^\circ$ and are at least 6\,s apart is used (10--51 pairs, 17--20\,s apart). Scores are averaged over the pairs of a trajectory, then over trajectories. \emph{Ground-truth consistency} compares the final frame, at the start pose, with the ground-truth first frame~\cite{Spatia}, and so also anchors the result to the real scene. Beyond our test set, we evaluate on the public Orbia benchmark~\cite{Orbia}, which scores camera control, visual quality, input preservation, content persistence, 3D self-consistency and temporal stability over 720 cases with an official evaluator, measuring memory together with a world model's other abilities.

\begin{table}[t]
\centering
\caption{\textbf{Performance on return and loop trajectories.} The 104 trajectories of \cref{tab:main}, split into 56 return and 48 loop trajectories. Cov.: coverage of the target view.}
\label{tab:cam}
\small
\setlength{\tabcolsep}{3.2pt}
\begin{tabular}{@{}lcccccc@{}}
\toprule
& \multicolumn{3}{c}{Return trajectories} & \multicolumn{3}{c}{Loop trajectories} \\
\cmidrule(lr){2-4}\cmidrule(l){5-7}
Method & \shortstack{PSNR$\uparrow$\\(dB)} & LPIPS$\downarrow$ & \shortstack{Cov.$\uparrow$\\(\%)} & \shortstack{PSNR$\uparrow$\\(dB)} & LPIPS$\downarrow$ & \shortstack{Cov.$\uparrow$\\(\%)} \\
\midrule
CaM~\cite{Context_as_Memory} & 14.62 & 0.381 & 96.7 & 11.93 & 0.564 & 71.4 \\
\method & 15.25 & 0.349 & 96.9 & \textbf{13.50} & \textbf{0.461} & \textbf{88.7} \\
\bottomrule
\end{tabular}
\end{table}

\subsection{Main Results}
\label{sec:exp_main}

\Cref{tab:main} compares the memory performance of \method\ with the baselines on the 104 test trajectories. \method\ is best on every consistency metric without raising the GPU memory of the generator. Against no memory, it raises revisit PSNR from 12.05 to 14.44\,dB and ground-truth PSNR from 11.37 to 13.90\,dB, and lowers DreamSim from 0.395 to 0.129. \Cref{fig:qual} gives examples: at the revisit every baseline replaces what it generated at the first visit, whereas \method\ restores the first-visit view.

How a memory stores and reads its content matters more than how much it holds. Full-KV keeps the entire history, yet it gains little over no memory at 4.5 times the GPU memory, because the generator cannot pick out the few relevant tokens among 20 seconds of history through attention alone~\cite{Denoising_vs_Memory,Memory_Specificity_Audit}. The 3D memories GEN3C and LSM-World also bring no gain: they stay within 0.02 of no memory in LPIPS and do not improve ground-truth PSNR, while using 5--6\,GiB more GPU memory. \method\ outperforms both on every metric.

\begin{table*}[t]
\centering
\caption{\textbf{Ablations on the address, the write rule and the read rule.} $^*$: significantly different from \method\ ($p<0.05$).}
\label{tab:ablation}
\small
\setlength{\tabcolsep}{5pt}
\begin{tabular}{@{}llcccccc@{}}
\toprule
 & Variant & \shortstack{Storage\\(MB)} & \shortstack{PSNR$\uparrow$\\(dB)} & SSIM$\uparrow$ & LPIPS$\downarrow$ & DINO$\uparrow$ & \shortstack{Dream-\\Sim$\downarrow$} \\
\midrule
-- & \method & 4.12 & 14.98 & 0.459 & 0.384 & 0.834 & 0.124 \\
-- & w/o memory & -- & 12.51$^*$ & 0.369$^*$ & 0.593$^*$ & 0.594$^*$ & 0.389$^*$ \\
\midrule
\multirow{2}{*}{Address} & estimated points as address~(\cref{sec:3d_mem}) & 6.56 & 12.86$^*$ & 0.352$^*$ & 0.515$^*$ & 0.677$^*$ & 0.264$^*$ \\
 & frames as address~(\cref{sec:frame_lib}) & 4.17 & 15.00 & 0.474$^*$ & 0.476$^*$ & 0.722$^*$ & 0.257$^*$ \\
\midrule
\multirow{2}{*}{Write} & w/o merging (store every viewpoint) & 7.11 & 14.58$^*$ & 0.449 & 0.411$^*$ & 0.812$^*$ & 0.145 \\
 & w/o keep-earliest (overwrite on merge) & 4.02 & 14.58$^*$ & 0.452 & 0.416$^*$ & 0.809$^*$ & 0.142$^*$ \\
\midrule
\multirow{2}{*}{Read} & w/o virtual keyframes (one source frame per slot) & 4.13 & 14.68 & 0.444$^*$ & 0.400 & 0.847 & 0.112 \\
 & w/o coverage selection (views ranked individually) & 4.10 & 14.96 & 0.463 & 0.399 & 0.814$^*$ & 0.142$^*$ \\
\bottomrule
\end{tabular}
\end{table*}

Context-as-Memory is the strongest baseline, and \cref{tab:cam} splits the comparison by trajectory type. On return trajectories the two memories are close, because the camera passes back through views that were stored as whole frames, and both cover 97\% of the target view with visible memory tokens. On loop trajectories, \method\ leads by 1.57\,dB in PSNR. There the camera returns from a new heading, so the target view is spread over many partially overlapping past frames. Four whole frames cover 71\% of it, whereas \method\ gathers visible patches from about eleven past frames and covers 89\%. The finer patch unit lets \method\ assemble a view that no single stored frame contains.

\begin{figure}[t]
\centering
\includegraphics[width=.95\columnwidth]{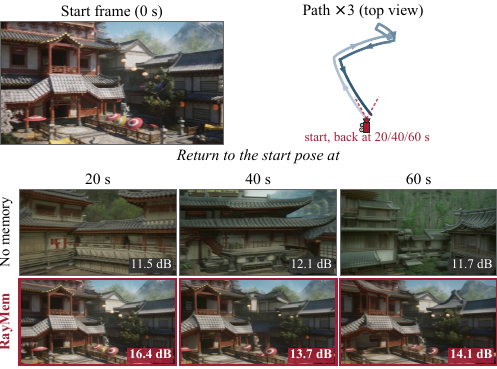}
\caption{\textbf{60-second generation.} Top: start frame and camera path, driven three times. Bottom: frames at the start pose; numbers: PSNR to the start frame. Frames brightened for print.}
\label{fig:long}
\end{figure}

\method\ also extends to longer generation. We further train it on 60-second sequences and drive a 20-second out-and-back path three times, so the start pose recurs at 20, 40 and 60\,s (\cref{fig:long}). Without memory, each return shows a different place (11.5--12.1\,dB PSNR to the start frame), whereas \method\ still shows the same town after 60 seconds (13.7--16.4\,dB). Over eight such paths, the 40-second return reaches 16.76\,dB PSNR against 13.47\,dB without memory.

\Cref{tab:orbia} compares \method\ with published world models on the Orbia benchmark. Of its six scores, content persistence measures whether revisited content is restored and 3D self-consistency whether the frames form one 3D scene; these two measure memory. \method\ reaches 69.47 in content persistence, on par with Lyra 2.0 (14B, 70.25) and HY-WorldPlay (8B, 69.84) and above GEN3C (7B, 68.58). Its 3D self-consistency of 68.17 is third, behind only WorldCrafter-Fast and HY-WorldPlay. Matrix-Game 3.5 stores the same latent patches but addresses them by estimated depth, and \method\ exceeds it by 8.7 and 13.6 points on the two scores. \method\ trails in visual quality and camera control, which depend on its 1.3B backbone. \method\ thus matches or exceeds the memory of 7--14B models with a 1.3B backbone, while its memory grows with the explored scene rather than with time. \Cref{fig:orbia_qual} shows revisits on real and rendered Orbia scenes, outside our training environments.

\subsection{Ablation Studies}
\label{sec:exp_ablation}

\begin{figure}[t]
\centering
\includegraphics[width=.95\columnwidth]{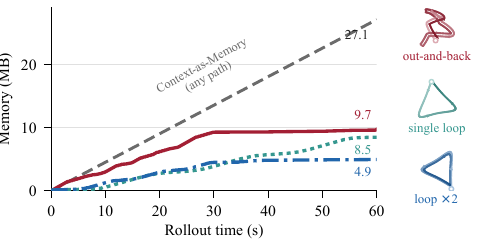}
\caption{\textbf{Memory size over 60-second rollouts} on three camera paths in one scene (right: paths from above).}
\label{fig:storage}
\end{figure}

We ablate the address, the write rule and the read rule of \method\ (\cref{tab:ablation}), and measure how its storage grows over time (\cref{fig:storage}). The ablations use half of the test set, 52 trajectories (28 return and 24 loop) with the same ratio of trajectory types as the full set, and each variant is compared with \method\ on the same trajectories by a Wilcoxon signed-rank test.

For the address, we keep the ray--patch interface and replace only what addresses the content: patches at points from estimated depth~\cite{DepthAnything3}, as in a 3D memory (\cref{sec:3d_mem}), or whole frames addressed by their camera pose at the same storage, as in a 2D memory (\cref{sec:frame_lib}). Estimated points, with the same write rule, fall to near no memory (PSNR 12.86 against 14.98\,dB). Depth error places the same content at different points, so only 37\% of written patches merge instead of 57\%, and the memory grows to 6.56\,MB while matching worse. Frames as addresses keep PSNR but lose the perceptual metrics (LPIPS 0.476 against 0.384), because a whole frame cannot cover a view seen from a new heading.

For writing, setting $\beta_0{=}\beta{=}0$ still merges the 26\% of patches whose rays repeat exactly on return paths, and stores the 31\% that \method\ merges across nearby cameras. It grows storage by 73\% and still lowers PSNR by 0.40\,dB, because near-duplicate records crowd the four slots. Overwriting a record on merge instead of keeping its earliest observation lowers PSNR by the same amount, because a drifted revisit then corrupts the memory.

For reading, filling each slot from one source frame instead of assembling a virtual keyframe lowers SSIM and PSNR, and ranking views individually instead of selecting them for coverage lowers DINO and DreamSim. The virtual keyframes set how precisely a revisit is reconstructed; coverage selection sets how much of the target the context covers.

\Cref{fig:storage} shows that storage follows the scene rather than time: a frame library grows linearly to 27.1\,MB after 60\,s on any path. \method\ grows only while the camera sees new content: it stops at the turning point of the out-and-back path (9.7\,MB), grows until the single loop closes (8.5\,MB), and stays near 4.9\,MB through the second lap of the double loop.

\section{Conclusion and Limitations}
\label{sec:conclusion}

We presented \method, a depth-free memory for video world models whose unit is the ray--patch record: a latent patch addressed by the exact ray along which it was observed. The address is patch-granular yet exact, so \method\ merges repeats and retrieves what a target view sees without estimating depth; among 2D and 3D memories re-implemented on Wan2.1-1.3B, it achieves the most consistent revisits.

\paragraph{Limitations and future work.}
\method\ assumes a largely static scene; extending it to dynamic content is left for future work.

\section*{LLM Usage Statement}
\label{sec:llm_usage}
We used LLMs (Claude Opus~5.5 and OpenAI Astra~6) in preparing this paper. They generated draft text, including the related-work discussion, and code from our instructions; the authors reviewed, edited and approved all of it. For the experiments, figures, data and research ideas, the tools only edited or refined content produced by the authors. The authors take full responsibility for the content of the paper.

\clearpage
\appendix
\setcounter{figure}{0}
\setcounter{table}{0}
\setcounter{equation}{0}
\renewcommand{\theHfigure}{supp.\arabic{figure}}
\renewcommand{\theHtable}{supp.\arabic{table}}
\renewcommand{\theHequation}{supp.\arabic{equation}}
\renewcommand{\dbltopfraction}{0.97}
\renewcommand{\textfraction}{0.05}
\renewcommand{\dblfloatpagefraction}{0.8}
\setcounter{dbltopnumber}{3}
\maketitlesupplementary

\noindent This supplement gives the implementation, the baselines and the test sets of the main paper, further ablations, and further qualitative results.

\section{Implementation Details}
\label{supp:method}

\paragraph{Record.}
The generator produces $640\times352$ video at 16 frames per second. The Wan VAE compresses space by $8\times$ and time by $4\times$, so a 20\,s rollout consists of 20 blocks of four latent frames of size $16\times44\times80$. A memory patch is the $2\times2$ latent cell that the DiT patchifies into one token ($64$ values, covering $16\times16$ pixels), so a frame yields $40\times22=880$ patches. The ray of a patch starts at the camera centre and passes through the centre of its cell. A record stores the latent patch in half precision, its source time and its pixel; its ray is recomputed from the camera of that time. After each block, the last video frame of every latent frame is decoded and re-encoded as a single image, so that each patch belongs to exactly one camera; this gives one write every 0.25\,s.

\paragraph{Write.}
A new patch is compared only with records that look in the same direction, that is, whose direction falls inside the pixel cell of the stored record in the record's own camera, and whose camera lies within $\beta$. It is discarded if a record lies within $\beta_0$, or if its latent, normalised per channel, is within $\delta$ of the latent of a record; otherwise it is stored. A stored latent is never updated. We use $\beta_0=0.1$ and $\beta=0.25$ in scene units, where one unit is the median camera path length per second of the training clips of the environment, so that $\beta$ equals one write step. $\delta=42.70$ is the 5th percentile of the squared distance of unrelated patch pairs on training latents.

\paragraph{Read.}
For each block, a record is a candidate if its ray enters, at some depth, the frustum of one of the four target cameras of the block and lies within $\theta_{\max}=60^\circ$ of its optical axis. This is a linear test on the ray and uses no depth. Records written in the last 2\,s, which the key--value cache already holds, are skipped. The candidates are drawn by direction into past write cameras, keeping for each pixel the record whose camera is nearest, which gives virtual keyframes; $m=4$ of these cameras are chosen greedily by the number of not-yet-shown candidates they add.

\paragraph{Memory tokens.}
The four slots of 880 tokens enter the generator as clean context. Each token keeps the rotary position of its source time and pixel and the PRoPE of its source camera; empty cells are masked, and memory tokens are not added to the key--value cache.

\section{Training}
\label{supp:training}

\method\ fine-tunes the 1.3B block-wise generator for 600 steps on the 2,400 training clips of 20\,s (AdamW, learning rate $10^{-6}$, batch 8 on eight H100 GPUs, linear warm-up of 20 steps, gradient clipping at norm 1) with teacher forcing over all blocks of a clip (\mainsec{3.4}). The memory of each block is read from a pool written with the ground-truth frames that precede the block, with the same write and read rules as at inference, and one sixth of the clips are trained without memory. The 60\,s stage continues from this model for 135 further steps on clips of 60\,s, mixed with batches of 20\,s clips. To imitate generation drift, each written frame of a 60\,s clip is, with probability 0.3, stored as $(1-s)\mathbf z+s\boldsymbol\epsilon$ with $s\sim\mathcal U[0.05,0.5]$. Inference uses 20 sampling steps and classifier-free guidance of 3.

\section{Baselines}
\label{supp:baselines}

\begin{figure*}[t]\centering\includegraphics[width=0.86\textwidth]{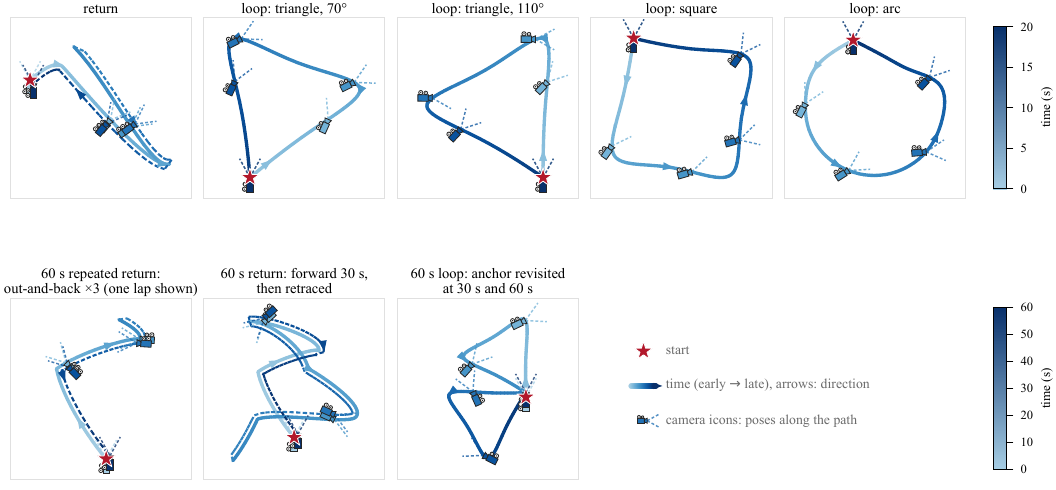}\caption{\textbf{Test trajectories seen from above} (AncientTempleEnv): top: one 20\,s return path and one loop of each shape; bottom: the three 60\,s path types. The return leg retraces the outbound leg exactly (drawn offset for visibility).}\label{fig:supp_traj}\end{figure*}

All baselines are implemented on the same 1.3B block-wise generator and fine-tuned from the same checkpoint with the same data, optimiser and 600 steps as \method. They are evaluated with the same seed image, commanded cameras, sampling steps and scorer, and every memory is written from generated frames only. Unless stated otherwise, the content of a memory reaches the generator through the four memory slots of \method.

\paragraph{No memory.} The generator sees only the key--value cache of the most recent blocks.

\paragraph{Full-KV.} The cache keeps the key--value states of every past block instead of the most recent ones, so that the generator attends over the whole history. The cache grows linearly with time and reaches a peak GPU memory of 54.73\,GiB at 20\,s.

\paragraph{Context-as-Memory.} Every generated frame is stored whole, with its camera. Before each block, the past frames are ranked by the field-of-view co-visibility of their camera with the target cameras, and the four highest-ranked frames fill the four slots. It differs from \method\ in the stored unit (whole frames) and in its write and read rules.

\paragraph{GEN3C.} Generated frames are lifted into a 3D cache with estimated depth (MoGe, as in the official pipeline) and the cache is rendered into the target cameras; the renderings are supplied to the generator through the memory slots.

\paragraph{LSM-World.} Each latent cell is stored as a 3D point at estimated depth (Depth Anything~3), carrying its latent. The points are projected into the target cameras with a z-buffer, and the warped latents and a hole mask condition the generator through a side branch; four past generated frames selected by voxel overlap with the target are also placed in the slots.

\paragraph{Estimated points as address.} The row ``estimated points as address'' of \maintab{4} (``DepthMem'' in \mainfig{1}) keeps everything of \method\ except the address: each patch is placed at the 3D point given by Depth Anything~3 on its generated frame, and the merge radius is applied to these points. The depth error $\varepsilon_0$ of the main paper is a representative value from the literature; the baselines use MoGe and Depth Anything~3 on generated frames. The variant is trained with the same recipe.

\paragraph{Frames as address.} The row ``frames as address'' of \maintab{4} (``keyframes'' in \mainfig{1}) keeps everything of \method\ except the memory: a library of 37 whole latent frames at the same storage. A generated frame is stored when its pose is novel, the newer frame of the most redundant pose pair is evicted, and the four stored frames whose poses are nearest to the target fill the four slots. It is trained with the same recipe.

\section{Test Sets and Evaluation Protocol}
\label{supp:data}

\begin{table*}[t]
\centering\small
\caption{\textbf{\maintab{1} split by trajectory type.} Self-consistency PSNR, LPIPS and DINO, and ground-truth PSNR (PSNR$_\mathrm{GT}$). Both PSNRs in dB.}
\label{tab:supp_main_split}
\setlength{\tabcolsep}{5pt}
\begin{tabular}{@{}lcccccccc@{}}
\toprule
& \multicolumn{4}{c}{Return (56)} & \multicolumn{4}{c}{Loop (48)} \\
\cmidrule(lr){2-5}\cmidrule(l){6-9}
Method & PSNR$\uparrow$ & LPIPS$\downarrow$ & DINO$\uparrow$ & PSNR$_\mathrm{GT}\uparrow$ & PSNR$\uparrow$ & LPIPS$\downarrow$ & DINO$\uparrow$ & PSNR$_\mathrm{GT}\uparrow$ \\
\midrule
No memory & 12.73 & 0.547 & 0.655 & 11.58 & 11.25 & 0.652 & 0.485 & 11.12 \\
Full-KV & 12.00 & 0.552 & 0.624 & 11.48 & 11.14 & 0.595 & 0.512 & 11.06 \\
Context-as-Memory & 14.62 & 0.381 & 0.844 & \textbf{14.28} & 11.93 & 0.564 & 0.662 & 11.95 \\
GEN3C & 12.27 & 0.575 & 0.622 & 11.31 & 11.19 & 0.649 & 0.457 & 10.94 \\
LSM-World & 12.59 & 0.542 & 0.629 & 11.39 & 10.89 & 0.649 & 0.464 & 10.82 \\
\midrule
\method & \textbf{15.25} & \textbf{0.349} & \textbf{0.872} & 14.18 & \textbf{13.50} & \textbf{0.461} & \textbf{0.783} & \textbf{13.57} \\
\bottomrule
\end{tabular}
\end{table*}
\begin{figure*}[t]\centering\includegraphics[width=0.9\textwidth]{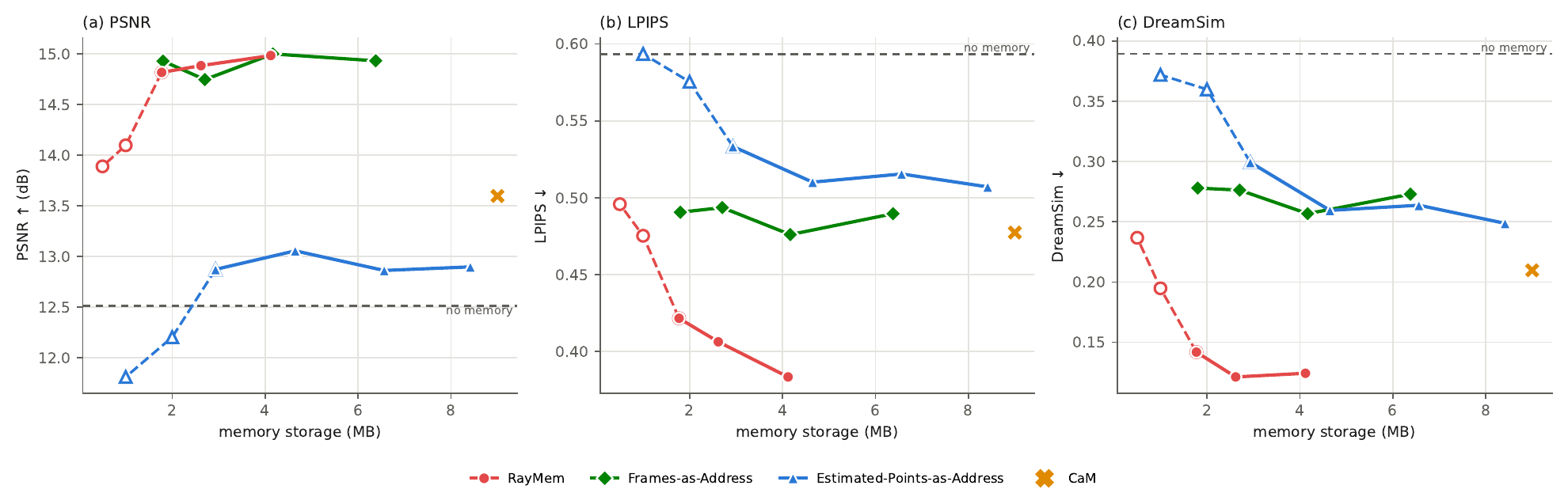}\caption{\textbf{Storage against quality at 20\,s} (52 test paths). Solid lines: the storage parameter of each address (merge radius $\beta$ for \method, stored frames for frames-as-address, merge radius for estimated points); dashed hollow extensions: fixed capacities with eviction. Lower is better for LPIPS and DreamSim.}\label{fig:supp_tradeoff}\end{figure*}

\paragraph{20\,s test set.}
The test set has 104 commanded camera paths of 20\,s, taken from eight recordings that are unseen in training, in the eight environments of the Context-as-Memory data, which the training set shares; each path starts from a ground-truth frame. 56 are return paths: the camera follows the recorded path for 10\,s and retraces it backwards, so that frame $320-t$ has the pose of frame $t$. 48 are loops, synthesised closed paths that come back to the start from a different heading: a rounded triangle with a $70^\circ$ (24) or $110^\circ$ (8) yaw swing, a rounded square (8), or a $270^\circ$ arc closed by a chord (8); the departure and arrival directions of travel differ by $30^\circ$--$150^\circ$. Each start is selected so that the revisited content leaves the view before the camera returns (the overlap with the start view drops to at most 5\%) and the revisit is at least 6\,s after the first visit, outside the 2\,s key--value window. Starts within one recording are at least 960 frames apart. \Cref{fig:supp_traj} shows the five path types.

\paragraph{60\,s test sets.}
The 60\,s evaluation uses three sets of eight paths each, built with the selection rules above in the held-out recordings. In the \emph{60\,s return set}, the camera follows a recording forward for 30\,s and then retraces it exactly, so that frames $t$ and $960-t$ share the commanded pose. The \emph{60\,s loop set} contains synthesised loops whose start anchor is revisited at 30\,s and at 60\,s from new headings. In the \emph{60\,s repeated-return set}, a 20\,s out-and-back path is driven three times, so the start pose recurs at 20, 40 and 60\,s (\mainfig{5}); its revisits are compared with the start frame.

\paragraph{Orbia.}
Orbia is a public benchmark that evaluates whether generated videos form a consistent 3D world, testing the preservation of the input scene, the persistence of newly generated content, and the agreement between views during exploration and revisit. Each of its 720 cases (480 short and 240 minute-long) starts from an input image, passes a cross-view query, discovers a new region, revisits that region after exploring elsewhere, and returns to the exact start pose. The official evaluator scores camera control, visual quality, input preservation, content persistence, 3D self-consistency and temporal stability, aggregated as in \maintab{2}. We run all 720 cases with the official evaluator.

\section{Additional Ablations and Analyses}
\label{supp:ablation}

\subsection{Return and loop trajectories}
\label{supp:abl_split}
\Cref{tab:supp_main_split} reports \maintab{1} split into the 56 return and the 48 loop trajectories. \method\ is best on every metric on the loops, where the gap to the strongest baseline is largest.

\subsection{Storage and quality}
\label{supp:sens}
\Cref{fig:supp_tradeoff} sweeps the storage parameter of each address at 20\,s: the merge radius of \method\ (solid), extended below its smallest storage by fixed capacities with eviction (dashed, hollow); the number of stored frames for the frames-as-address variant; the merge radius and capacities for the estimated-points variant; Context-as-Memory keeps every frame. At every matched storage, \method\ has the best LPIPS and DreamSim.

\section{Qualitative Results}
\label{supp:qual}

\begin{figure*}[p]\centering\includegraphics[width=\textwidth]{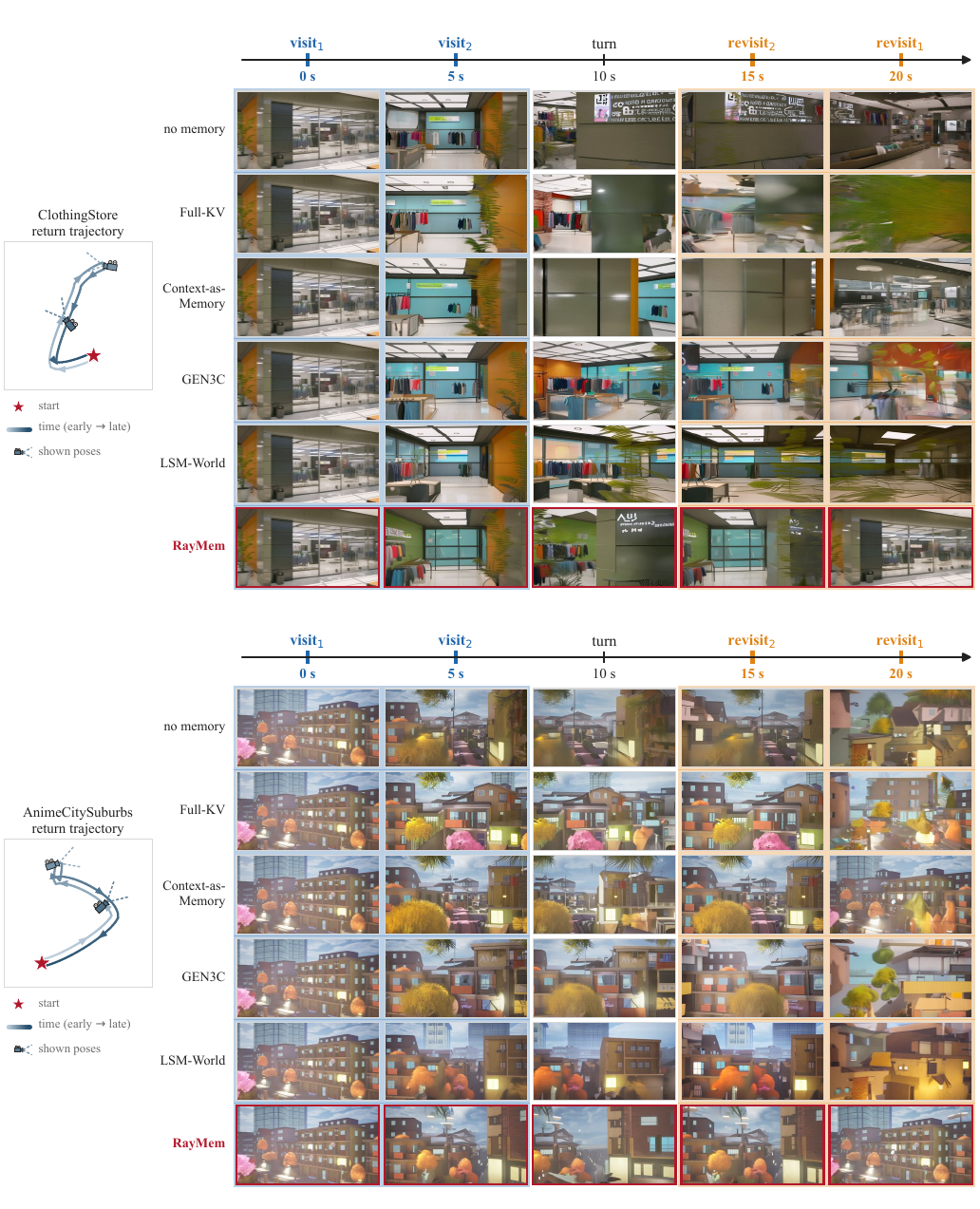}\caption{\textbf{Revisits on 20\,s return trajectories (I).}}\label{fig:q_ret1}\end{figure*}

\begin{figure*}[p]\centering\includegraphics[width=\textwidth]{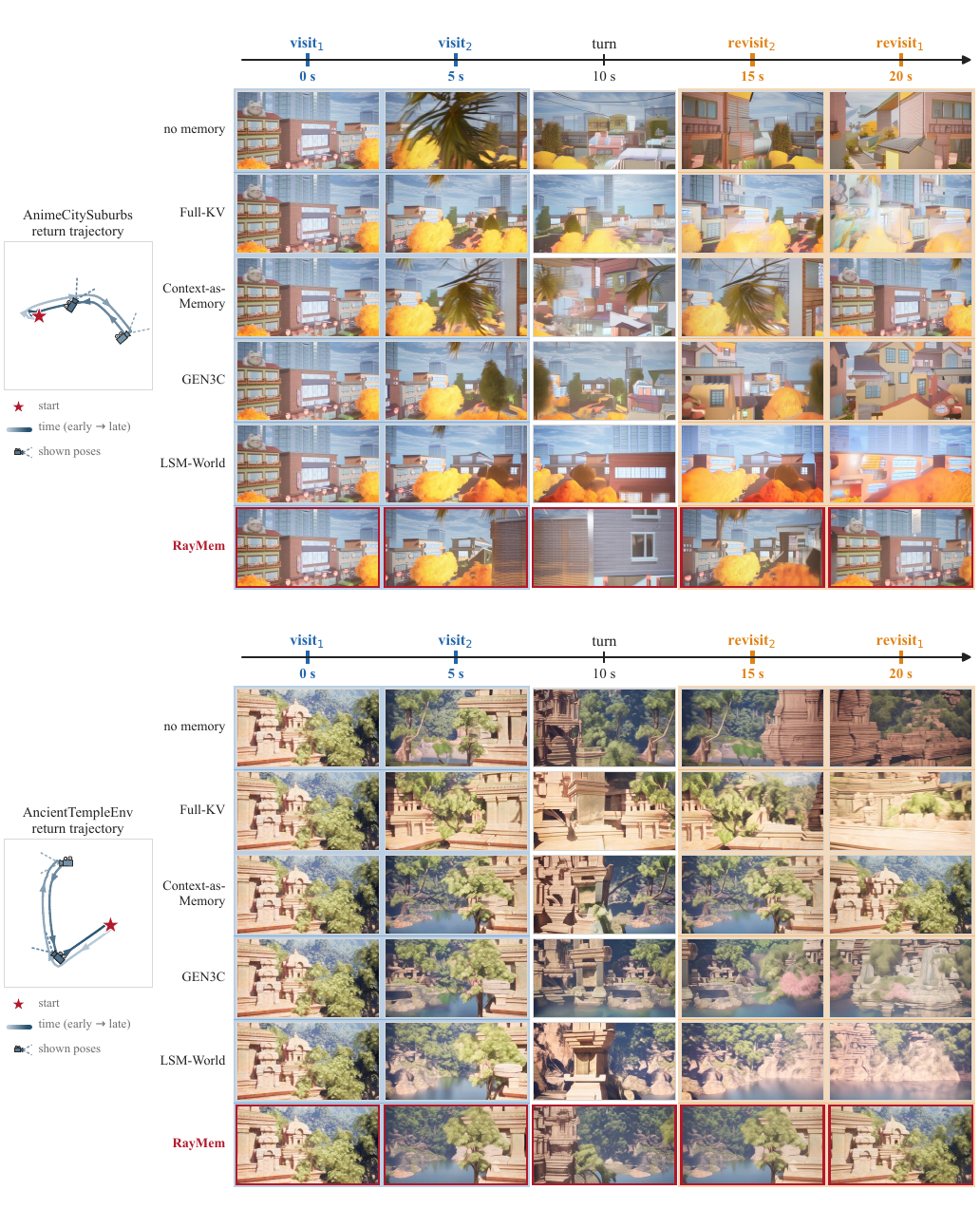}\caption{\textbf{Revisits on 20\,s return trajectories (II).}}\label{fig:q_ret2}\end{figure*}

\begin{figure*}[p]\centering\includegraphics[width=\textwidth]{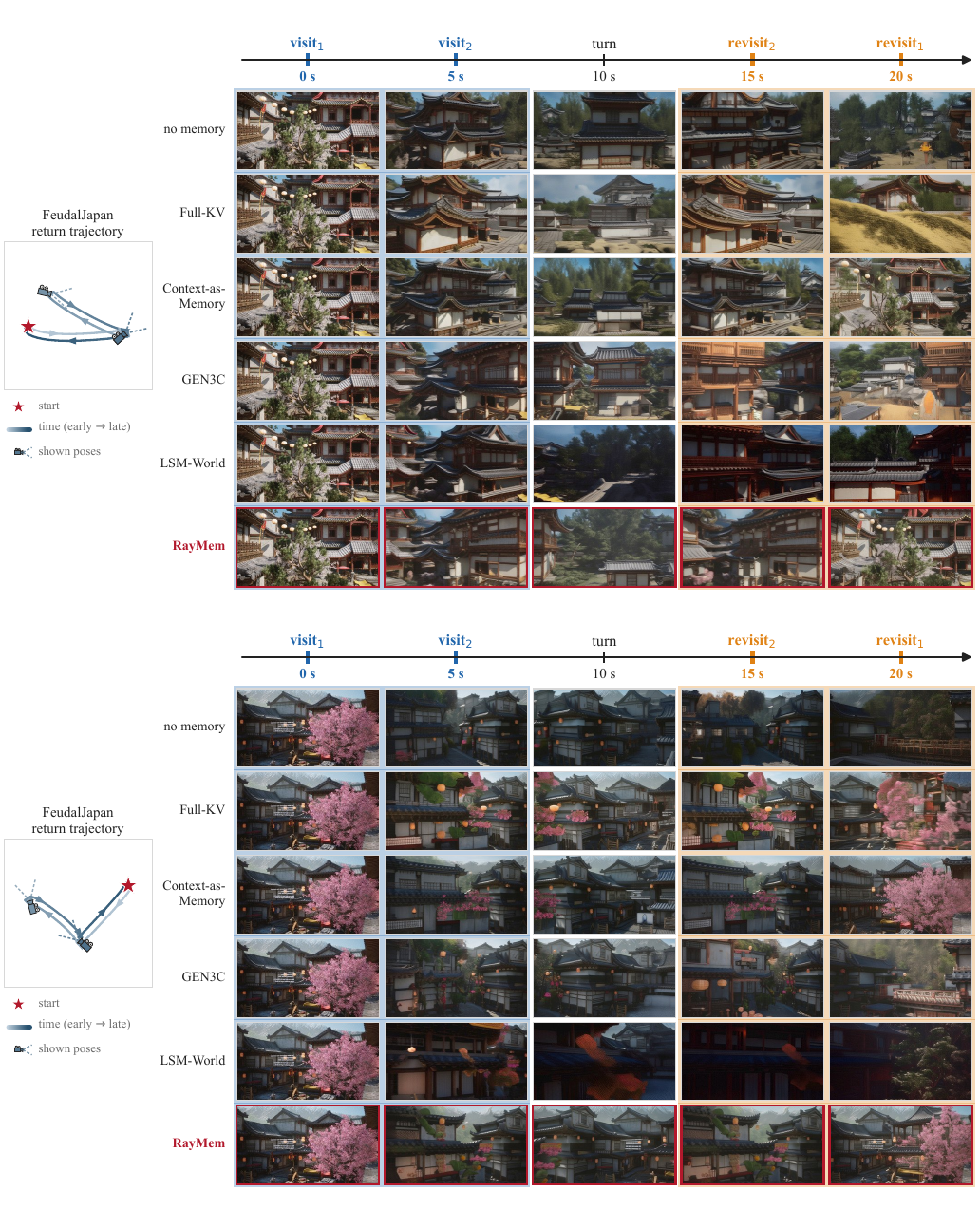}\caption{\textbf{Revisits on 20\,s return trajectories (III).}}\label{fig:q_ret3}\end{figure*}

\begin{figure*}[p]\centering\includegraphics[width=\textwidth]{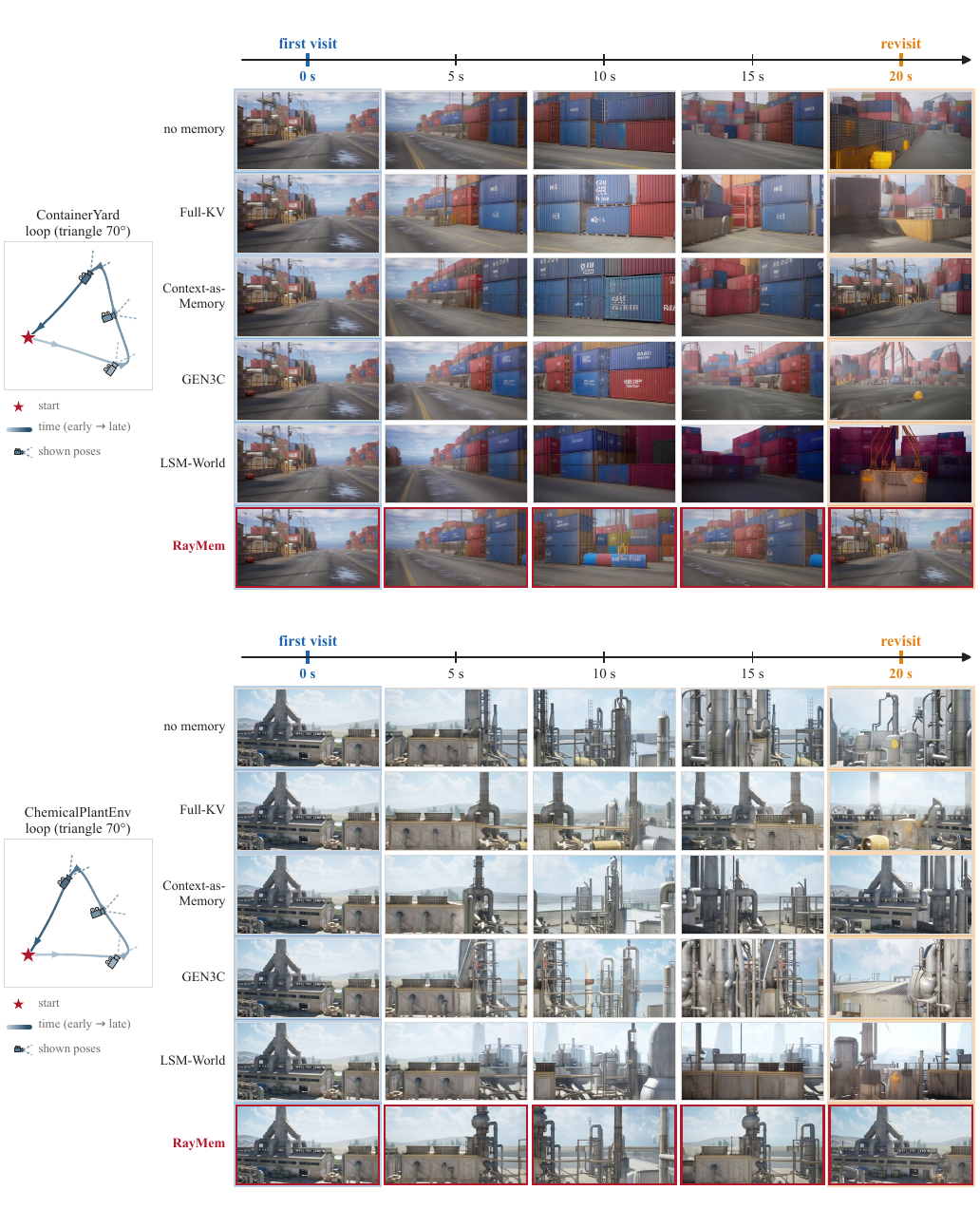}\caption{\textbf{Revisits on 20\,s loop trajectories (I).}}\label{fig:q_loop1}\end{figure*}

\begin{figure*}[p]\centering\includegraphics[width=\textwidth]{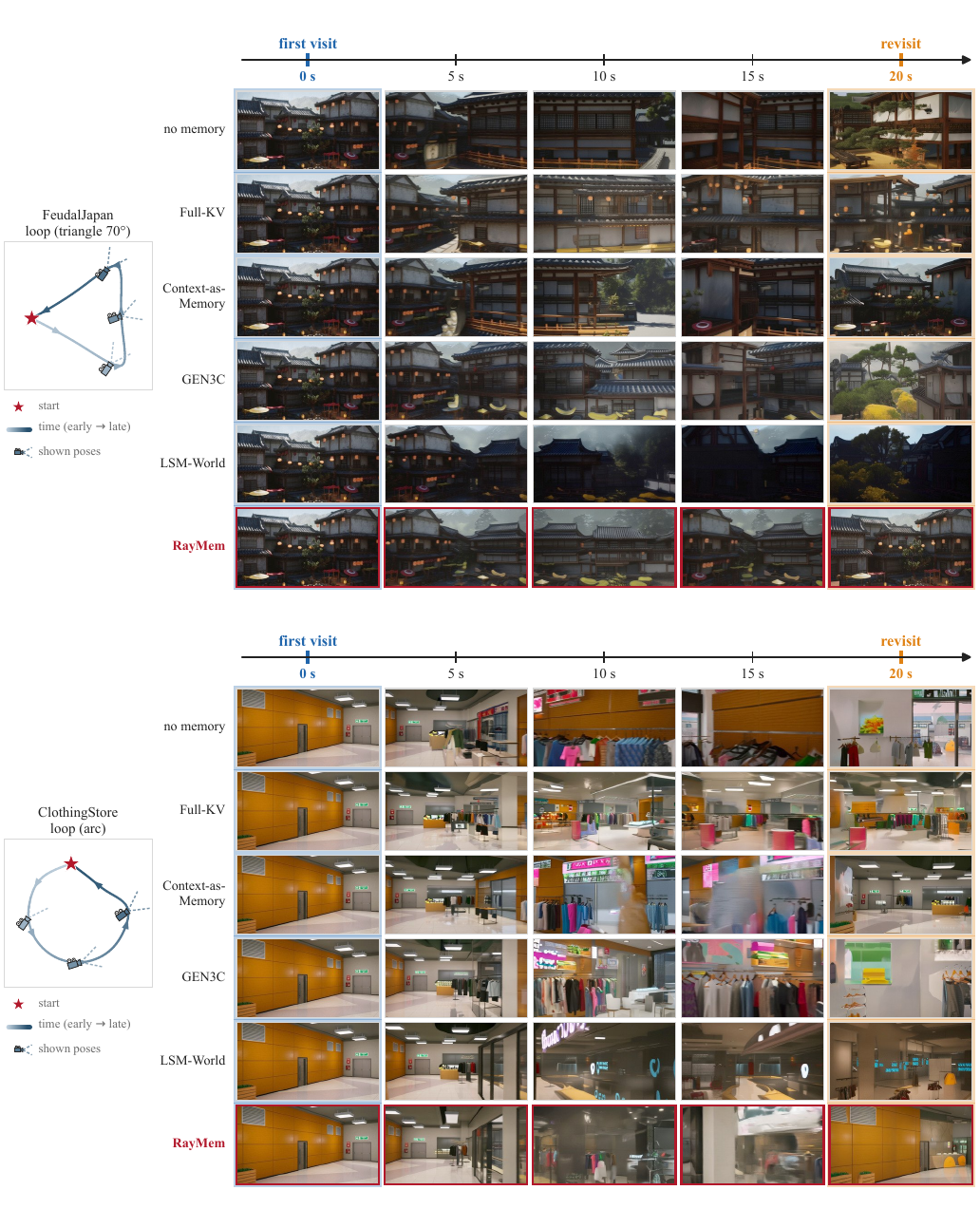}\caption{\textbf{Revisits on 20\,s loop trajectories (II).}}\label{fig:q_loop2}\end{figure*}

\begin{figure*}[p]\centering\includegraphics[width=\textwidth]{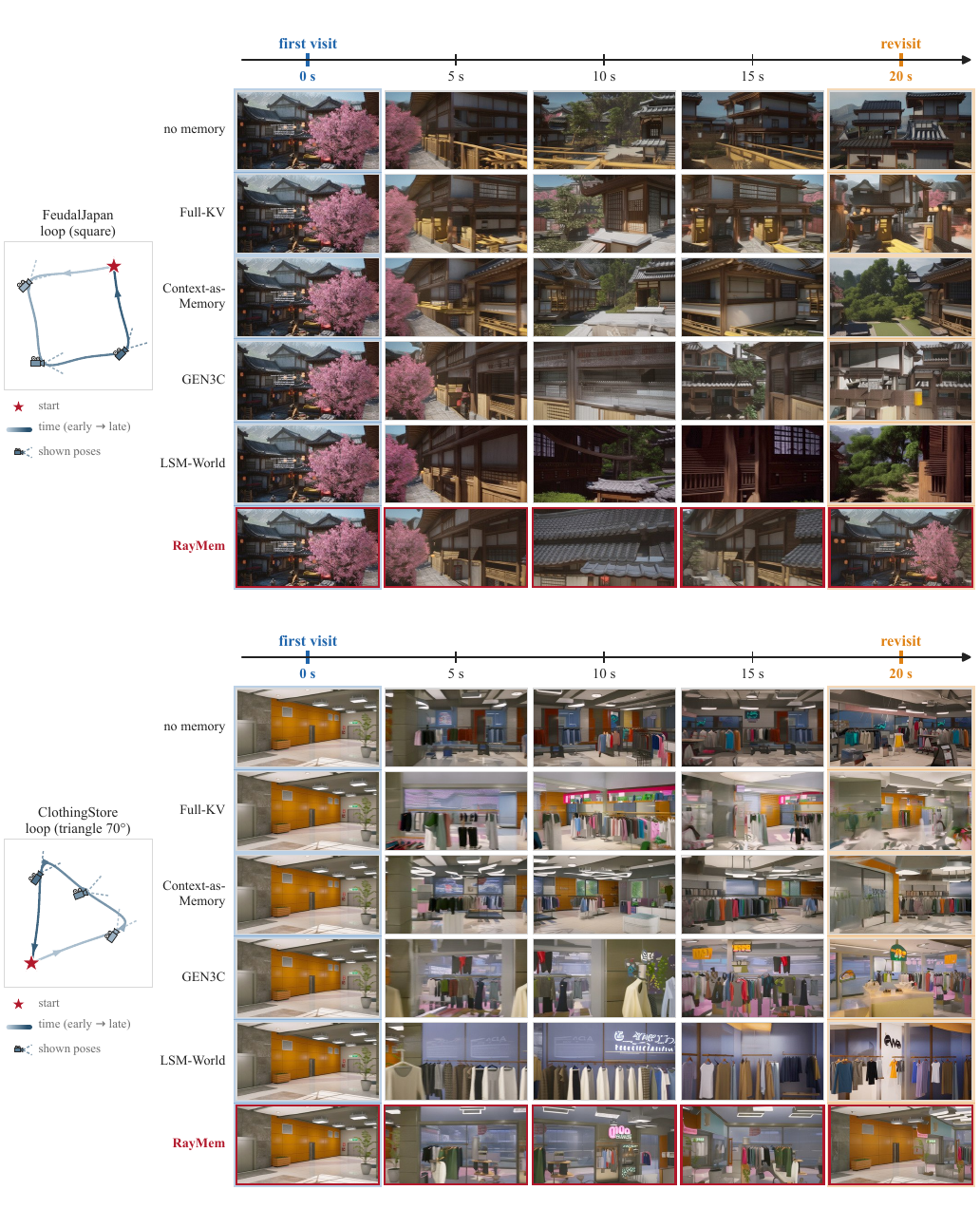}\caption{\textbf{Revisits on 20\,s loop trajectories (III).}}\label{fig:q_loop3}\end{figure*}

\begin{figure*}[p]\centering\includegraphics[width=\textwidth]{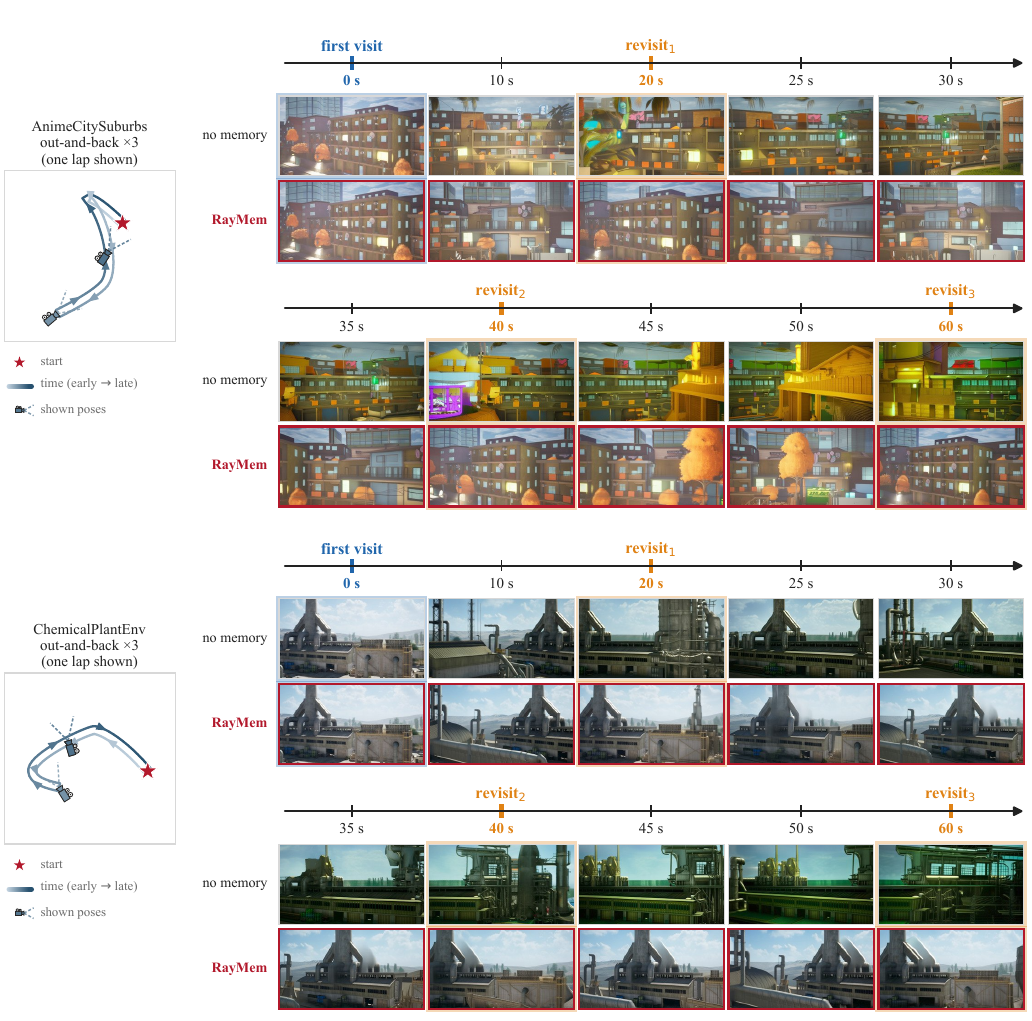}\caption{\textbf{60\,s repeated-return trajectories (I):} a 20\,s out-and-back path driven three times, shown on two time banks; the start pose recurs at 20, 40 and 60\,s; the inset shows one lap.}\label{fig:q_l3}\end{figure*}

\begin{figure*}[p]\centering\includegraphics[width=\textwidth]{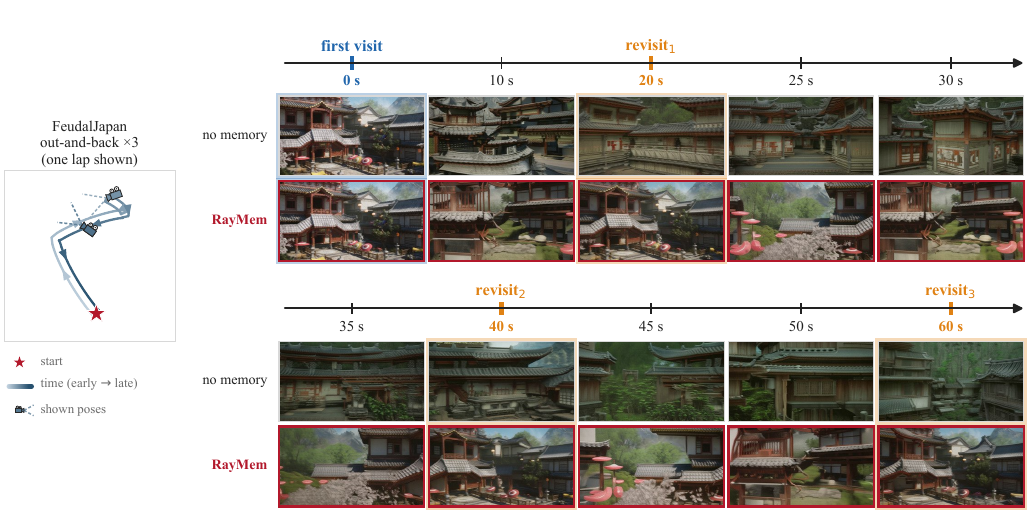}\caption{\textbf{60\,s repeated-return trajectories (II).}}\label{fig:q_l3b}\end{figure*}

\begin{figure*}[p]\centering\includegraphics[width=\textwidth]{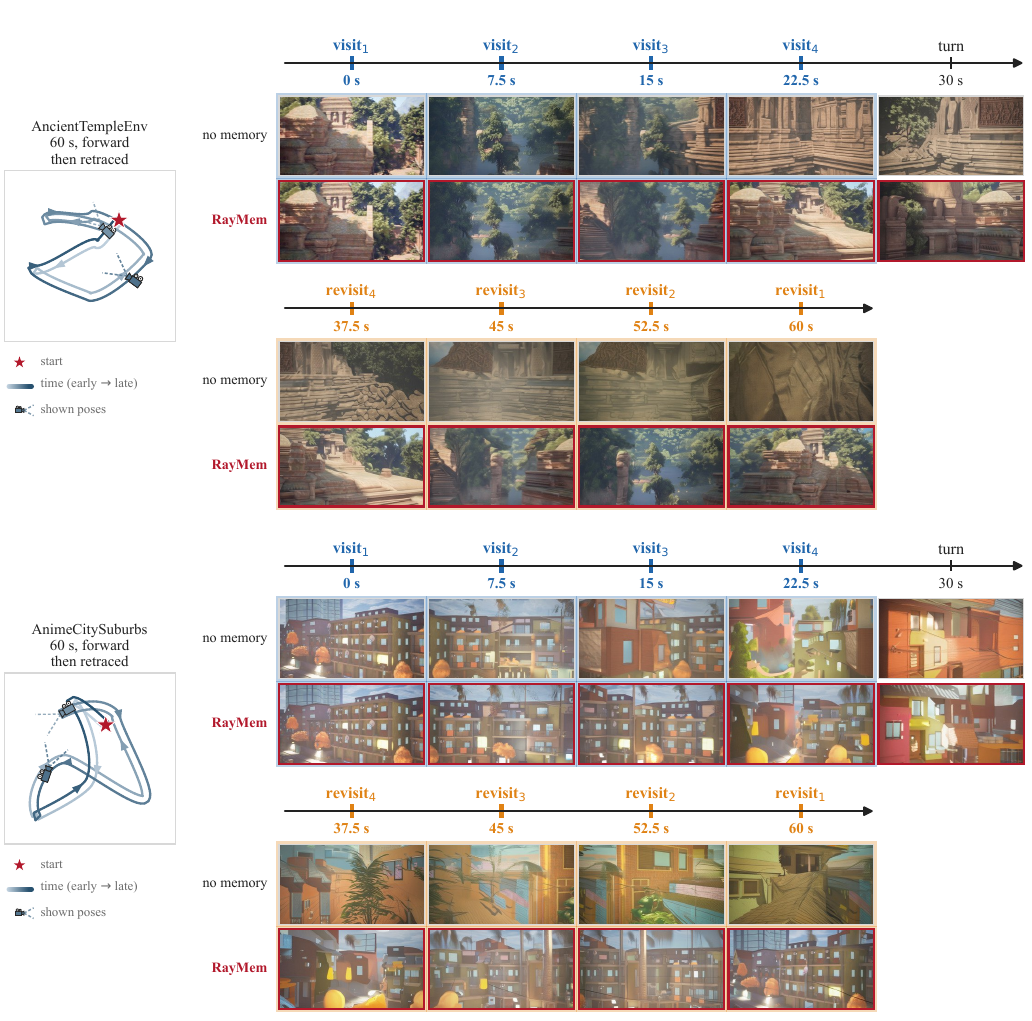}\caption{\textbf{60\,s return trajectories (I):} the camera follows a recording for 30\,s and retraces it exactly, shown on two time banks; visit$_k$ and revisit$_k$ share the commanded pose.}\label{fig:q_r60a}\end{figure*}

\begin{figure*}[p]\centering\includegraphics[width=\textwidth]{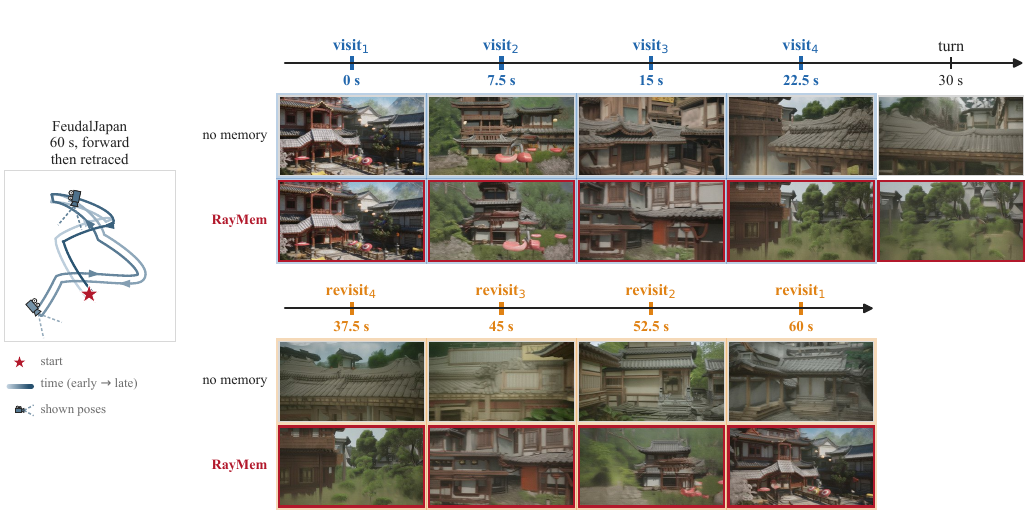}\caption{\textbf{60\,s return trajectories (II).}}\label{fig:q_r60b}\end{figure*}

\begin{figure*}[p]\centering\includegraphics[width=\textwidth]{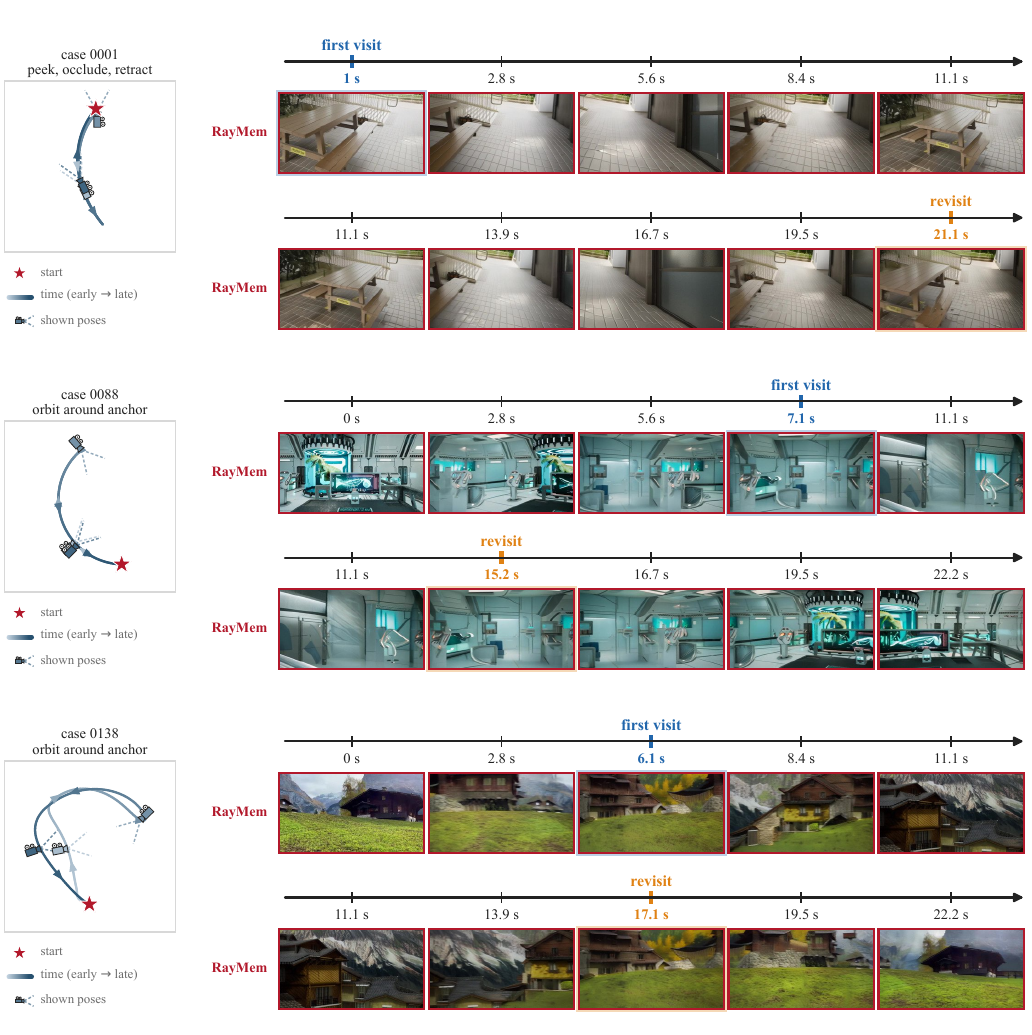}\caption{\textbf{Orbia cases of \method\ (I).} Official evaluation rollouts; axis marks: the official first visit and revisit of the queried content.}\label{fig:orbia_own1}\end{figure*}

\begin{figure*}[p]\centering\includegraphics[width=\textwidth]{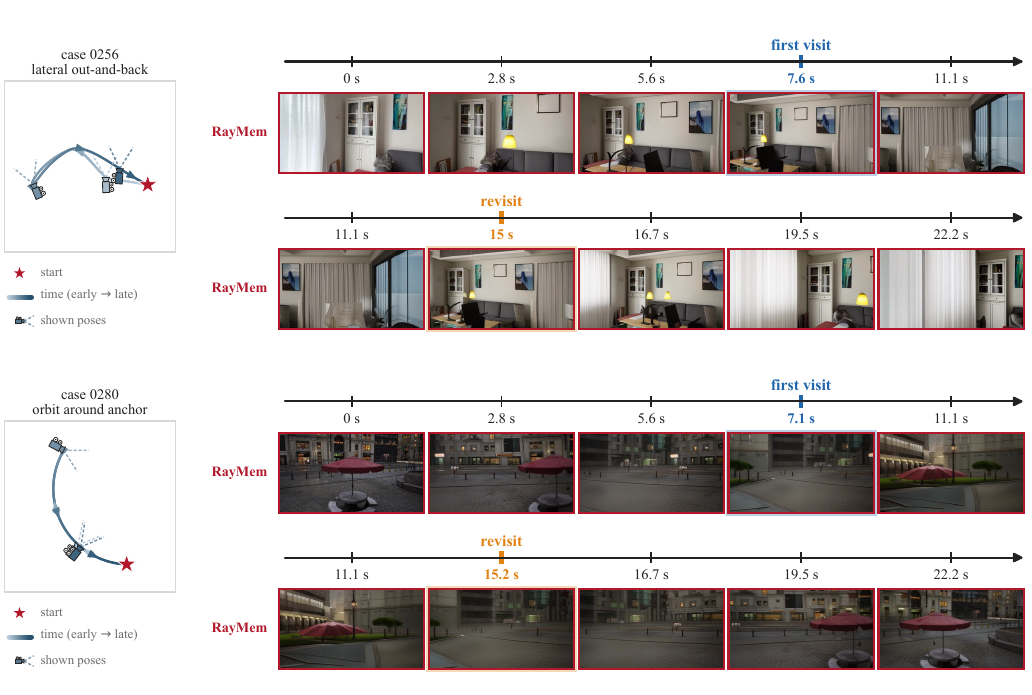}\caption{\textbf{Orbia cases of \method\ (II).}}\label{fig:orbia_own2}\end{figure*}

\begin{figure*}[p]\centering\includegraphics[width=\textwidth]{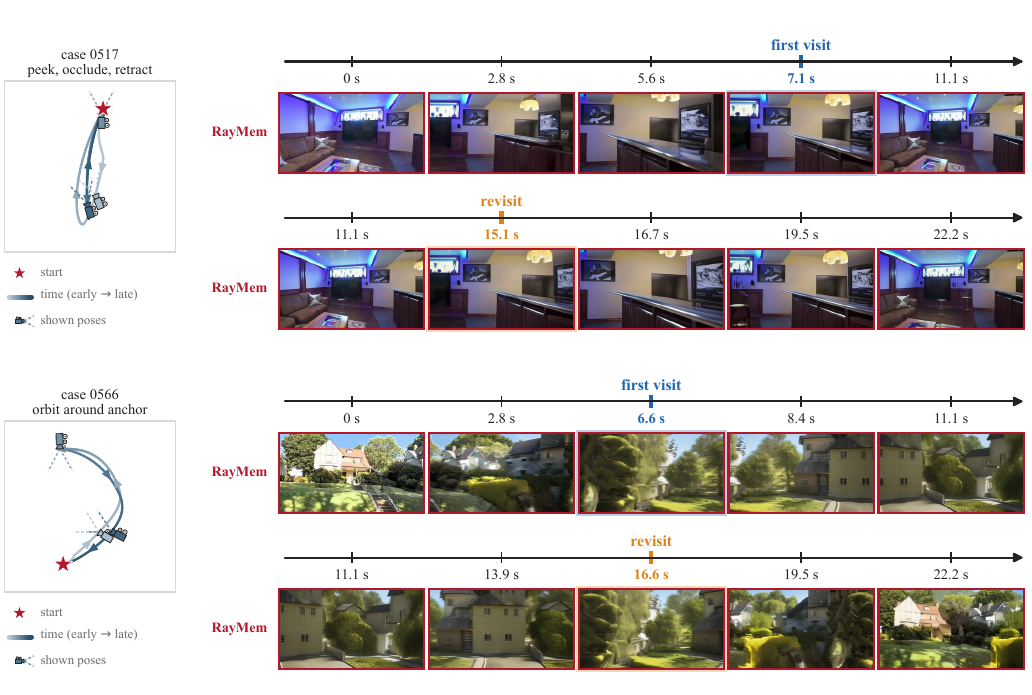}\caption{\textbf{Orbia cases of \method\ (III).}}\label{fig:orbia_own3}\end{figure*}

\begin{figure*}[p]\centering\includegraphics[width=0.95\textwidth]{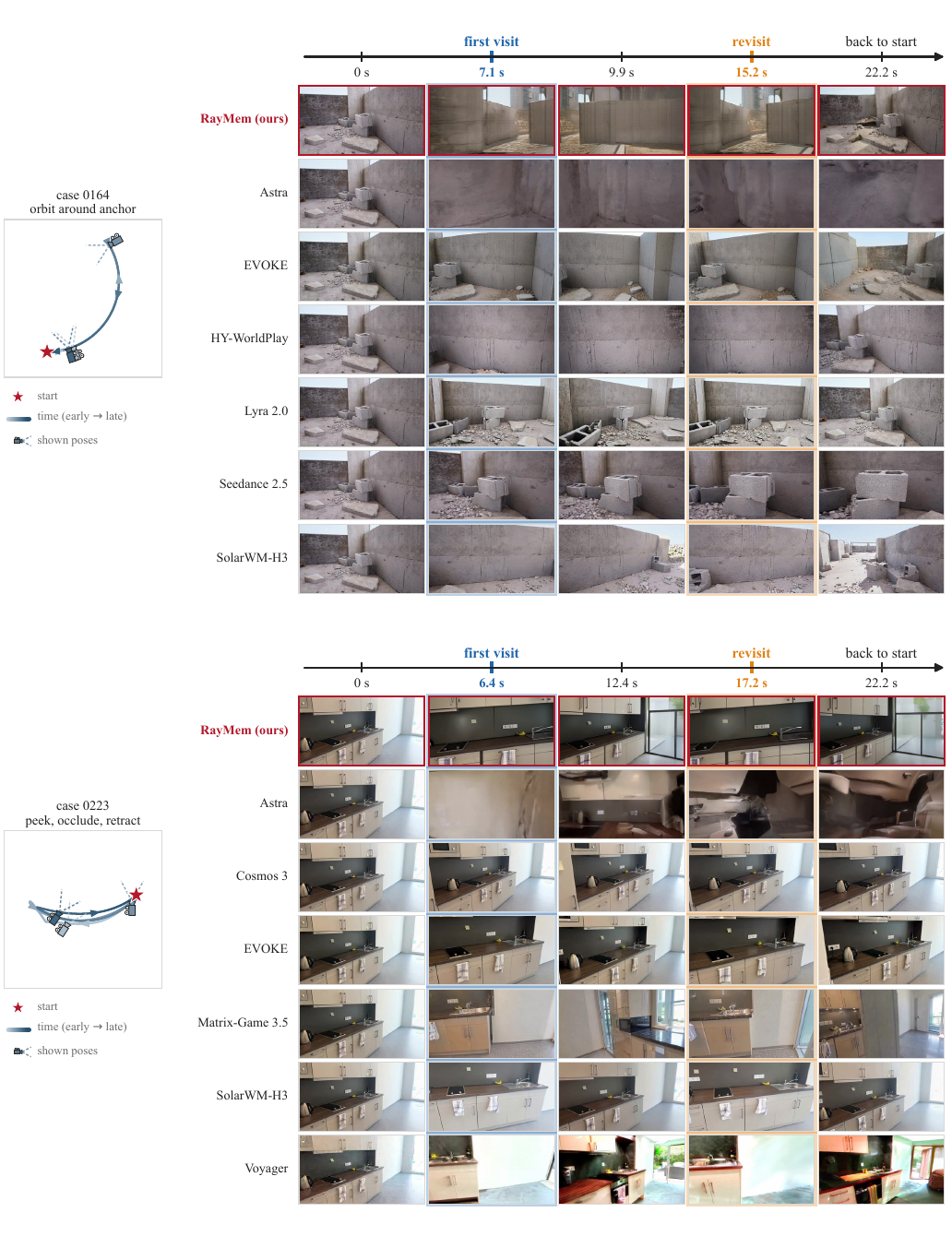}\caption{\textbf{Orbia comparison-gallery cases (I):} \method\ and the showcased models, sampled at the same moments.}\label{fig:orbia_pub22a}\end{figure*}

\begin{figure*}[p]\centering\includegraphics[width=\textwidth]{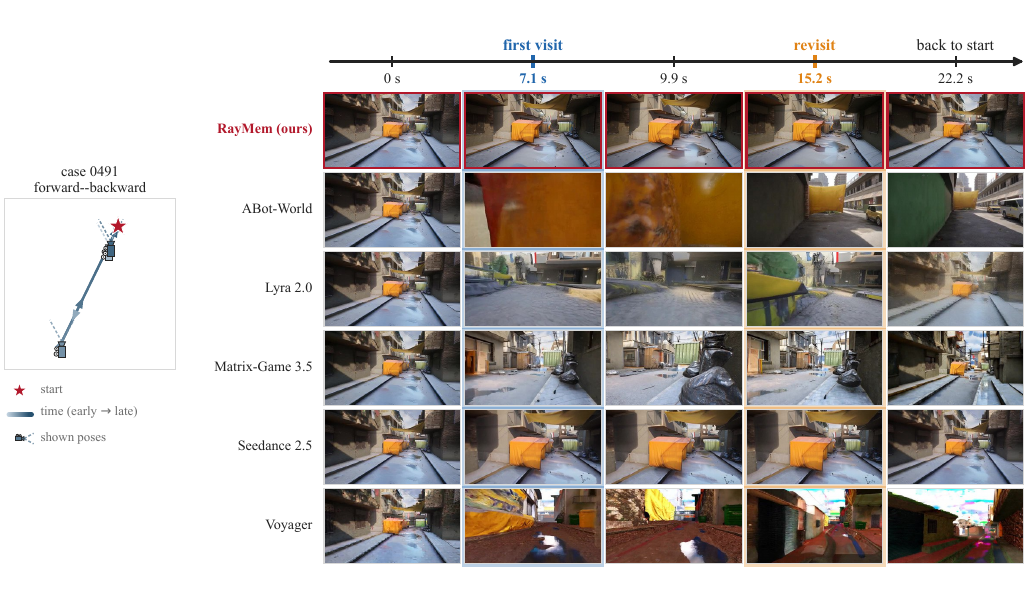}\caption{\textbf{Orbia comparison-gallery cases (II).}}\label{fig:orbia_pub22b}\end{figure*}

\Cref{fig:q_ret1,fig:q_ret2,fig:q_ret3} follow the six selected return trajectories, \cref{fig:q_loop1,fig:q_loop2,fig:q_loop3} the six loops, and \cref{fig:q_l3,fig:q_l3b,fig:q_r60a,fig:q_r60b} the 60\,s rollouts, each case unrolled over two time banks. Rows are methods (\method\ framed red) and columns are the moments marked on the time axis; the 0\,s column is the shared input frame. Blue marks first visits and orange revisits. The inset shows the commanded path from above (light$\to$dark: time; star: start). \Cref{fig:orbia_own1,fig:orbia_own2,fig:orbia_own3} show seven Orbia cases of \method, and \cref{fig:orbia_pub22a,fig:orbia_pub22b} compare \method\ with the models of the official Orbia gallery.



\end{document}